\documentclass[letterpaper]{article} 
\usepackage[preprint]{aaai2027}  
\usepackage[hyphens]{url}  
\usepackage{graphicx} 
\usepackage{natbib}  
\usepackage{caption} 
\usepackage{algorithm}
\usepackage{algorithmic}
\usepackage{multirow}
\usepackage{multicol}
\usepackage{makecell}
\usepackage{xcolor}
\usepackage[hidelinks]{hyperref}

\usepackage{newfloat}
\usepackage{listings}
\DeclareCaptionStyle{ruled}{labelfont=normalfont,labelsep=colon,strut=off} 
\floatstyle{ruled}
\newfloat{listing}{tb}{lst}{}
\floatname{listing}{Listing}

\usepackage{booktabs}
\usepackage{amsmath,amsfonts}
\usepackage{colortbl}
\definecolor{mygreen}{HTML}{70AD47}
\definecolor{myred}{HTML}{C00000}

\newcommand{\mathsmall}[1]{%
  \mathchoice
    {\scalebox{0.8}{$\displaystyle #1$}}
    {\scalebox{0.8}{$\textstyle #1$}}
    {\scalebox{0.8}{$\scriptstyle #1$}}
    {\scalebox{0.8}{$\scriptscriptstyle #1$}}
}

\newcommand{\mathtiny}[1]{%
  \mathchoice
    {\scalebox{0.7}{$\displaystyle #1$}}
    {\scalebox{0.7}{$\textstyle #1$}}
    {\scalebox{0.7}{$\scriptstyle #1$}}
    {\scalebox{0.7}{$\scriptscriptstyle #1$}}
}

\title{Anomaly-Distilled Lightweight Transformers for Visual Anomaly Detection}
\author{
    Ximiao Zhang\textsuperscript{\rm 1},
    Min Xu\textsuperscript{\rm 2}\corresponding,
    Zheng Zhang\textsuperscript{\rm 1},
    Xiuzhuang Zhou\textsuperscript{\rm 1}\corresponding
}
\affiliations{
    \textsuperscript{\rm 1}School of Intelligent Engineering and Automation, Beijing University of Posts and Telecommunications\\
    \textsuperscript{\rm 2}College of Information and Engineering, Capital Normal University\\
    2024010482@bupt.cn, xumin@cnu.edu.cn, zhangzheng@bupt.edu.cn, xiuzhuang.zhou@bupt.edu.cn
}

\begin{document}

\maketitle
\pagestyle{plain}
\thispagestyle{plain}

\begin{abstract}
Existing visual anomaly detection methods rely heavily on the strong representational capabilities of pretrained vision models. However, the high-dimensional feature representations of these models incur substantial computational overhead, hindering their practical deployment in real-world scenarios with stringent cost-efficiency constraints. In this work, we focus on compact feature representation learning for visual anomaly detection. Specifically, we propose an anomaly representation learning pipeline comprising two key components: Hierarchical Multi-Anchor Distillation and Anomaly-Aware Supervised Refinement. The proposed pipeline transfers multi-scale anomaly representations from large-scale pretrained models to low-dimensional lightweight backbones, while injecting general anomaly knowledge across multiple domains, thereby substantially improving computational efficiency while preserving powerful discriminative capability for anomaly detection. Based on this pipeline, we develop ADiT, a family of lightweight \textbf{A}nomaly-\textbf{Di}stilled \textbf{T}ransformer backbones. Each backbone in the ADiT family contains fewer than 10M parameters and achieves high-speed inference at over 100 FPS with an input resolution of 512$\times$512. ADiT matches the anomaly detection performance of large-scale pretrained models on both industrial and medical benchmarks, and demonstrates consistent effectiveness across multi-class, single-class, and few-shot settings, making it particularly suitable for deployment in resource-constrained environments.
\end{abstract}

\begin{links}
    \link{Code}{https://github.com/cnulab/ADiT}
\end{links}

\section{Introduction}

Visual anomaly detection (VAD) aims to identify and localize anomalous regions in images and has broad applications in industrial inspection~\citep{bergmann2019mvtec, zou2022spot} and medical image analysis~(\citealp{bao2024bmad,zhang2024mediclip}; \citealp{ZHANG2026SSFMAMBA}). Recent VAD methods rely heavily on large-scale pretrained models, whose rich and fine-grained representations facilitate the detection of diverse anomaly patterns. However, these models typically contain tens of millions of parameters or more, posing substantial challenges for deployment in resource-constrained environments and latency-sensitive applications. More fundamentally, VAD has representation requirements distinct from those of general visual recognition. Tasks such as image classification and semantic segmentation primarily rely on category-aware semantic representations, whereas VAD seeks to identify deviations from normal patterns and places greater emphasis on multi-level appearance and structural cues encoded at different network depths. This distinction suggests that the full representational capacity of a foundation model may not be necessary for VAD. Motivated by this observation, we investigate whether anomaly-relevant visual knowledge can be transferred to a compact backbone without compromising anomaly discriminability.

\begin{figure}[t]
  \centering
   \includegraphics[width=\linewidth]{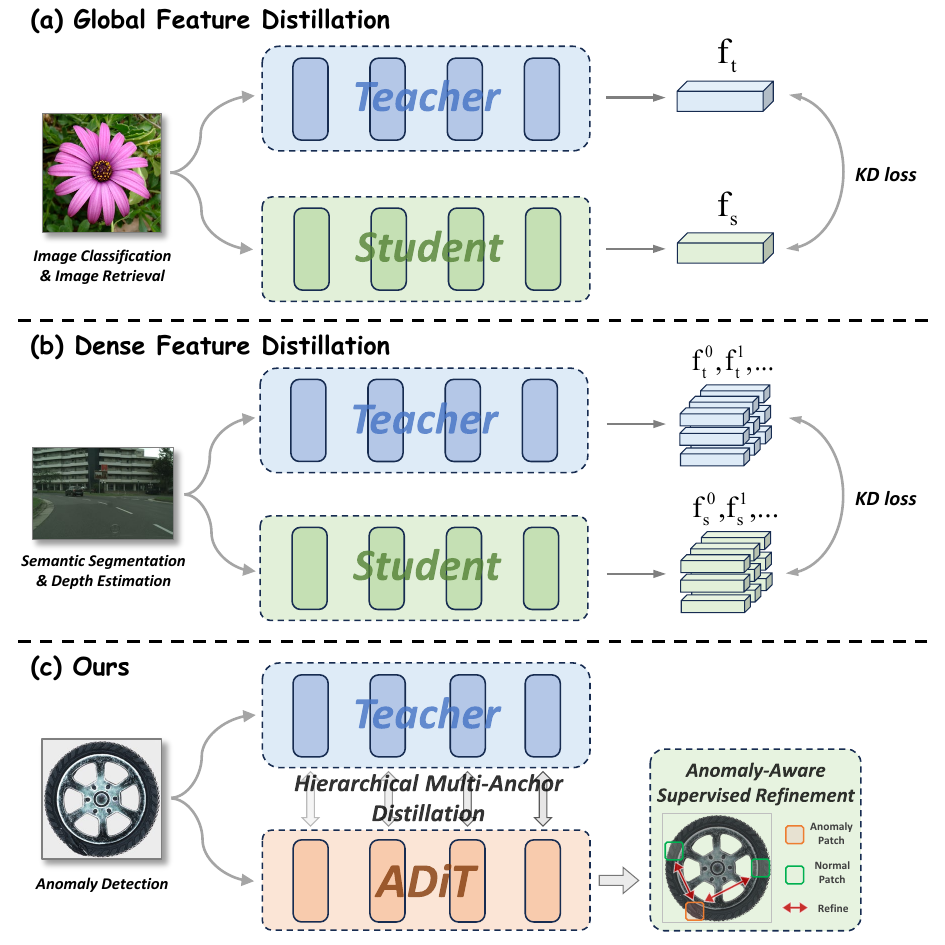}
   \caption{Comparison of our anomaly representation learning pipeline with existing KD paradigms. (a) Global Feature Distillation transfers the teacher's global feature representations; (b) Dense Feature Distillation transfers high-level fine-grained representations; (c) our pipeline transfers multi-scale representations and injects general anomaly knowledge for enhanced anomaly discrimination.}
   \label{fig:fig1}
   \vspace{-0.2cm}
\end{figure}

Knowledge Distillation (KD) is a prevalent approach for knowledge transfer and model compression. However, existing KD paradigms are not designed around the representation requirements of VAD. Specifically, global feature distillation~\citep{wu2023tinyclip, yang2024clip}, illustrated in Fig. \ref{fig:fig1}(a), transfers image-level representations from teacher to student and is well suited to semantic recognition tasks such as classification and retrieval. In contrast, dense feature distillation~\citep{shu2021channel, yang2024vitkd, zhang2025accessing}, shown in Fig. \ref{fig:fig1}(b), aligns the student with the teacher by matching high-level dense features, typically extracted from the final feature map, making it effective for dense prediction tasks such as semantic segmentation and depth estimation. However, anomaly detection relies on rich multi-scale representations to capture diverse abnormal patterns. Existing multi-scale distillation frameworks are either specifically designed for CNN-based architectures~\citep{chen2021distilling, zhu2023scalekd} or tailored to particular downstream tasks~\citep{yu2023dipnet, dharejo2024multi}, limiting their applicability to general anomaly representation learning. To address these limitations, we propose \textbf{H}ierarchical \textbf{M}ulti-\textbf{A}nchor \textbf{D}istillation (HMAD), as shown in Fig. \ref{fig:fig1}(c), which leverages multiple anchors to comprehensively transfer the teacher model's multi-scale representation capability, while incorporating a \textbf{H}ierarchical \textbf{D}ecayed \textbf{S}upervision strategy (HDS) to stabilize training and improve anomaly detection performance. In addition, we introduce \textbf{A}nomaly-\textbf{A}ware \textbf{S}upervised \textbf{R}efinement (AASR), a novel approach that incorporates external anomaly knowledge into the distillation process. Using large-scale annotated anomaly image-mask pairs, AASR mines challenging anomalous-normal patch pairs and refines their feature-space separation, thereby enhancing the model's anomaly-discriminative capability.

Based on the proposed pipeline, we develop ADiT, a family of lightweight \textbf{A}nomaly-\textbf{Di}stilled \textbf{T}ransformer backbones. ADiT is trained on over two million images from natural and diverse industrial and production domains, and consists of three model variants: ADiT-Small, ADiT-Base, and ADiT-Large, with 3.1M, 5.5M, and 9.7M parameters, respectively. Benefiting from their compact architectures, all ADiT variants process 512$\times$512 images at over 100 FPS on GPU and over 20 FPS on CPU. When integrated as encoders into retrieval- and reconstruction-based detectors, ADiT performs comparably to substantially larger DINOv3 encoders~\citep{simeoni2025dinov3} across industrial and medical anomaly detection benchmarks, and remains effective under multi-class, single-class, and few-shot settings. These results demonstrate that task-oriented compact representation learning offers a practical and efficient solution for VAD. Our main contributions are summarized as follows:
\begin{itemize}
\item We propose a principled anomaly representation learning pipeline that combines Hierarchical Multi-Anchor Distillation with Anomaly-Aware Supervised Refinement. This pipeline enables lightweight vision backbones to match the performance of large foundation models while delivering substantial improvements in computational efficiency.   
\item We introduce ADiT, a family of lightweight anomaly detection backbones (3.1M–9.7M parameters, $>$100 FPS at 512 $\times$ 512) that attain a favorable accuracy-efficiency trade-off for resource-constrained deployment. 
\item We conduct extensive evaluations across industrial and medical benchmarks under multi-class, single-class, and few-shot settings. The results consistently demonstrate the effectiveness of the proposed anomaly representation learning pipeline and the strong generalization capability of ADiT, confirming its practical feasibility.
\end{itemize}

\section{Related Work}

\textbf{Anomaly Representation Learning.} Robust visual representations are crucial for anomaly detection. Early methods~\citep{ruff2018deep, golan2018deep} learned such representations in a self-supervised manner through carefully designed pretext tasks. However, due to the limited number of training samples, the quality of the learned representations was often constrained. Subsequent studies~\citep{cohen2020sub, reiss2021panda} showed that transferring representations pretrained on large-scale external datasets, such as ImageNet~\citep{deng2009imagenet}, can substantially improve anomaly detection performance. Vision Transformer (ViT) architectures~\citep{dosovitskiy2021an}, owing to their ability to learn rich patch-level representations through large-scale pretraining, have been increasingly adopted as backbones in modern anomaly detection methods. To better adapt pretrained features to anomaly detection, several approaches further incorporate feature distribution optimization~\citep{rippel2021transfer} or contrastive learning~\citep{reiss2023mean, yao2026adpretrain} for additional performance gains. In contrast, our work focuses on learning compact anomaly representations for efficient detection, which diverges somewhat from the motivations of prior studies. A closely related work, EfficientAD~\citep{batzner2024efficientad}, improves detection efficiency by training a compact fully convolutional model to mimic the multi-scale outputs of a large WideResNet backbone~\citep{zagoruyko2016wide}, achieving millisecond-level inference at 256 $\times$ 256 resolution. However, it is specifically designed for CNN architectures and does not fully exploit the rich anomaly knowledge contained in existing data, potentially limiting its generalization ability.

\textbf{Anomaly Detection with Pretrained Features.} Due to the scarcity of real anomalous samples, most methods only model the feature distribution of normal samples for anomaly detection. This section reviews two categories of methods closely related to our work: reconstruction-based methods and retrieval-based methods. Reconstruction-based methods~(\citealp{zhang2024realnet, guo2025dinomaly}; \citealp{guo2025one}; \citealp{zhang2026logico}) learn to reconstruct normal images and detect anomalies based on the reconstruction errors of unseen anomalous patterns. Owing to their simple workflow and reliable performance, they have become a popular paradigm in anomaly detection. Retrieval-based methods~\citep{roth2022towards, zhang2026trainingnecessary} detect anomalies by retrieving nearest-neighbor image patches from constructed memory banks. Their training-free property makes them highly suited for rapid deployment in cold-start and few-shot scenarios. By integrating ADiT into these methods, our work significantly improves computational efficiency while preserving anomaly detection performance, making them more practical for real-world deployment.

\begin{figure*}[t]
\centering
\includegraphics[width=\linewidth]{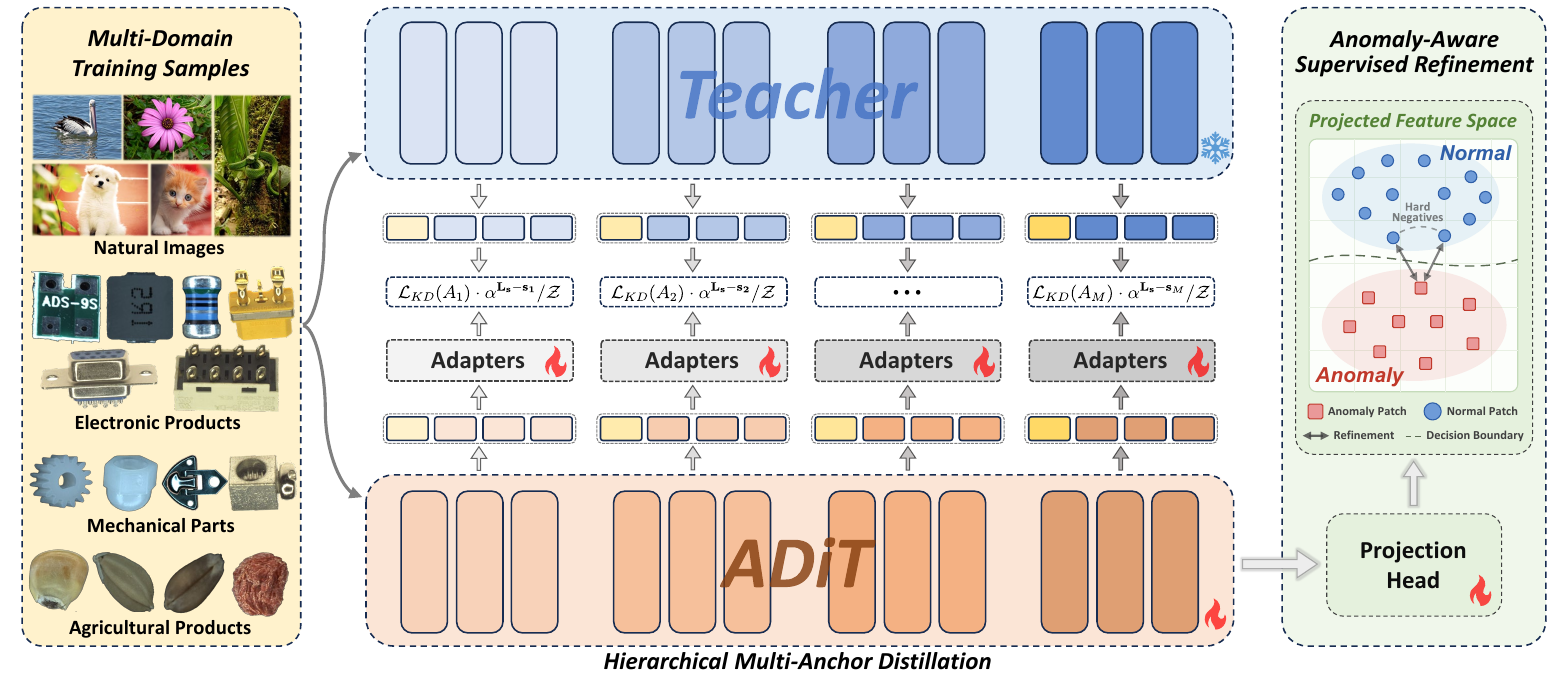}
\vspace{-0.1cm}
\caption{Overview of the proposed anomaly representation learning pipeline, which consists of Hierarchical Multi-Anchor Distillation (HMAD) and Anomaly-Aware Supervised Refinement (AASR). HMAD transfers multi-domain and multi-scale knowledge from large-scale teacher models to low-dimensional ADiT models through multiple distillation anchors and Hierarchical Decayed Supervision (HDS). AASR refines the feature representations of ADiT to enhance its anomaly discriminability.}
\vspace{-0.1cm}
\label{fig:fig2}
\end{figure*}

\section{Method}

In this section, we present the proposed anomaly representation learning pipeline and the ADiT model family, as illustrated in Fig. \ref{fig:fig2}. We first introduce the two core components of our pipeline: Hierarchical Multi-Anchor Distillation (HMAD) and Anomaly-Aware Supervised Refinement (AASR). We then describe the detailed configurations of the ADiT models, followed by the anomaly detection methods used for evaluation.

\subsection{Hierarchical Multi-Anchor Distillation}

\begin{figure}[t]
  \centering
   \includegraphics[width=\linewidth]{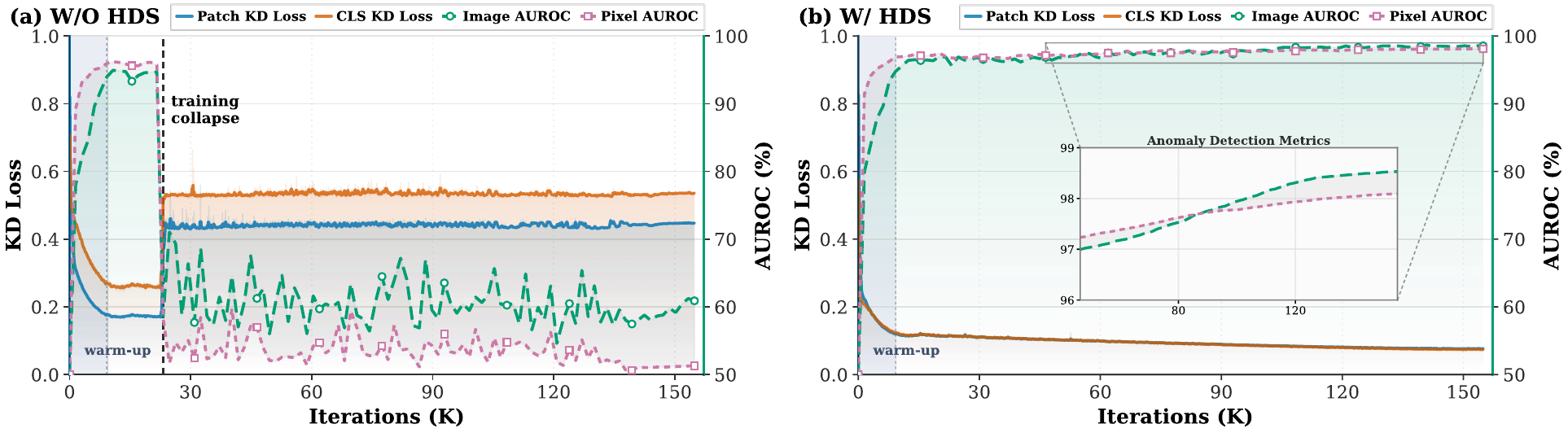}
   \caption{Effect of HDS on the stability of multi-anchor distillation. (a) Without HDS, the model suffers from training collapse after the warm-up phase. (b) With HDS, training remains stable, leading to continuous improvement in anomaly detection performance.}
   \vspace{-0.2cm}
   \label{fig:fig3}
\end{figure}

Existing anomaly detection methods typically rely on the multi-scale representation of pretrained models. Specifically, given an image $X \in \mathbb{R}^{H \times W \times 3}$, they first extract multi-scale feature maps: $\{\mathbf{f}_1,\mathbf{f}_2,\cdots,\mathbf{f}_M\}=\mathbf{F}(X)$, and then aggregate these features to predict the anomaly map: $ \mathcal{S}= \Phi(\mathbf{f}_1,\mathbf{f}_2,\cdots,\mathbf{f}_M) \in \mathbb{R}^{H \times W}$, where $\Phi(\cdot)$ denotes the anomaly detection model. Based on the above formulation, we propose Hierarchical Multi-Anchor Distillation (HMAD), which simultaneously transfers both CLS-token and patch-token representations from a frozen teacher to a compact student at multiple network depths. Specifically, we first define a set of distillation anchors as: $\mathcal{A}=\{(\mathbf{s}_m,\mathbf{t}_m)\}_{m=1}^{M}$, where the $m$-th anchor $A_m \in \mathcal{A}$ indicates that the $\mathbf{s}_m$-th intermediate layer of the student model is aligned with the $\mathbf{t}_m$-th intermediate layer of the teacher. For the anchor $A_m = (\mathbf{s}_m, \mathbf{t}_m)$, we extract the corresponding intermediate-layer representations from the student and teacher models, respectively:
\begin{equation}
\label{eq:equ1}
\mathbf{f}_{\mathbf{s},m}^{\mathtiny{\mathrm{CLS}}}, \mathbf{f}_{\mathbf{s},m}^{\mathtiny{\mathrm{Patch}}} = \mathbf{F}_{\mathbf{s},m}^{\mathtiny{\mathrm{S}}}(X), \quad \mathbf{f}_{\mathbf{t},m}^{\mathtiny{\mathrm{CLS}}}, \mathbf{f}_{\mathbf{t},m}^{\mathtiny{\mathrm{Patch}}} = \mathbf{F}_{\mathbf{t},m}^{\mathtiny{\mathrm{T}}}(X),
\end{equation}
where the superscripts $\mathrm{CLS}$ and $\mathrm{Patch}$ denote the class token and patch tokens of the corresponding layer, respectively. Then, the distillation loss for anchor $A_m$ can be formulated as:
\begin{equation}
\begin{aligned}
\mathcal{L}_{\mathtiny{KD}}(A_m)
&={}
\lambda_{\mathrm{CLS}}
\Bigl[
1-\cos\Bigl(
\phi_m^{\mathtiny{\mathrm{CLS}}}\bigl(\mathbf{f}_{\mathbf{s},m}^{\mathtiny{\mathrm{CLS}}}\bigr),
\mathbf{f}_{\mathbf{t},m}^{\mathtiny{\mathrm{CLS}}}
\Bigr)
\Bigr]
\\
+&
\frac{\lambda_{\mathrm{Patch}}}{N}
\sum_{n=1}^{N}
\Bigl[
1-\cos\Bigl(
\phi_m^{\mathtiny{\mathrm{Patch}}}
\bigl(\mathbf{f}_{\mathbf{s},m}^{\mathtiny{\mathrm{Patch}}}\mathsmall{(n)}\bigr),
\mathbf{f}_{\mathbf{t},m}^{\mathtiny{\mathrm{Patch}}}\mathsmall{(n)}
\Bigr)
\Bigr],
\end{aligned}
\label{eq:equ2}
\end{equation}
where $N$ denotes the number of patch tokens; $\phi_{m}^{\mathtiny{\mathrm{CLS}}}(\cdot), \phi_{m}^{\mathtiny{\mathrm{Patch}}}(\cdot): \mathbb{R}^{\mathrm{C}_{\mathbf{s}}} \rightarrow \mathbb{R}^{\mathrm{C}_{\mathbf{t}}}$ denote the class-token and patch-token adapters for dimensional alignment, respectively; $\cos(\cdot,\cdot)$ denotes the cosine similarity function; and $\lambda_{\mathrm{CLS}}$ and $\lambda_{\mathrm{Patch}}$ are the weighting coefficients for the two loss terms. In practice, however, when simultaneously distilling multiple anchors, we observe training collapse, as illustrated in Fig. \ref{fig:fig3}(a). We attribute this instability to frequent updates of shallow representations, whose perturbations propagate through more subsequent blocks and accumulate during optimization. This may induce feature-distribution drift and training collapse, helping explain why existing distillation pipelines~\citep{wu2022tinyvit, zhang2025accessing} typically supervise only high-level representations. To quantitatively characterize this effect, we provide a first-order propagation analysis. Let $\mathbf{f}_{l} = B_{l}(\mathbf{f}_{l-1};\theta_{l})$ denote the feature representation at the $l$-th layer of the student model, where $B_l$ denotes the corresponding Transformer block parameterized by $\theta_{l}$. Suppose that the distillation loss $\mathcal{L}_{\mathtiny{KD}}(A_m)$ induces a small perturbation $\Delta \mathbf{f}_{\mathbf{s}_m}$ at the $\mathbf{s}_m$-th layer. Under a first-order Taylor approximation, its propagation to a subsequent deeper layer $r > s_m$ satisfies:
\begin{equation}
\label{eq:equ3}
\Delta \mathbf{f}_{r} \approx J_{\mathsmall{\mathbf{s}_m \to r}}\Delta \mathbf{f}_{\mathbf{s}_m}, \; J_{\mathsmall{\mathbf{s}_m \to r}} = \frac{\partial \mathbf{f}_r}{\partial \mathbf{f}_{\mathbf{s}_m}} = \prod_{\mathsmall{l=\mathbf{s}_m+1}}^{r}\frac{\partial B_{\mathsmall{l}}}{\partial \mathbf{f}_{\mathsmall{l-1}}}.
\end{equation}
We then characterize the cumulative influence of $\mathcal{L}_{\mathtiny{KD}}(A_m)$ on the student model by defining the Cumulative Propagation Sensitivity (CPS) function $\Gamma(\cdot)$ as:
\begin{equation}
\label{eq:equ4}
\Gamma(\mathbf{s}_m) = \sum_{\mathsmall{r=\mathbf{s}_m}}^{\mathbf{L}_s} \left\| J_{\mathsmall{\mathbf{s}_m \to r}} \right\|, \quad  \sum_{\mathsmall{r=\mathbf{s}_m}}^{\mathbf{L}_s} \left\| \Delta \mathbf{f}_r \right\| \leq \Gamma(\mathbf{s}_m) \left\| \Delta \mathbf{f}_{\mathbf{s}_m} \right\|, 
\end{equation}

\noindent where $\mathbf{L}_\mathbf{s}$ denotes the total number of layers in the student model. The CPS function quantifies the cumulative propagation effect of perturbations introduced at the current anchor, offering a quantitative perspective on the stability of multi-anchor distillation. We assume that the local propagation sensitivity of each Transformer block is bounded by $\left\|\partial B_l/\partial \mathbf{f}_{\mathsmall{l-1}} \right\|\leq\rho$, while the identity mapping at the anchor layer yields $\left\| J_{\mathbf{s}_m\rightarrow\mathbf{s}_m} \right\|=1$. Accordingly, we obtain the following principled upper bound for the CPS function:
\begin{equation}
\label{eq:equ5}
\Gamma(\mathbf{s}_m) \leq C \exp \left(  \tau (\mathbf{L}_s-\mathbf{s}_m) \right),
\end{equation}
where $C>0$ is a coefficient independent of the anchor depth, and $\tau \geq 0$ denotes the non-negative propagation growth rate, with $\rho=\exp(\tau)$. 
Based on the principled upper bound in Eq.~\eqref{eq:equ5}, we can conclude that the influence of an anchor is depth-dependent, with shallower anchors potentially exerting an exponentially larger cumulative influence. To compensate for this propagation effect, we propose Hierarchical Decayed Supervision (HDS), which assigns exponentially decaying supervision weights to anchors at different hierarchical levels. The overall distillation loss is formulated as:
\begin{equation}
\label{eq:equ6}
\mathcal{L}_{\mathtiny{\mathrm{HMAD}}}(\mathcal{A})=\sum_{m=1}^{M}\frac{\alpha^{\mathbf{L}_\mathbf{s}-\mathbf{s}_m}}{\mathcal{Z}}\mathcal{L}_{\mathtiny{KD}}(A_m),
\end{equation}
where $\alpha = \exp(-\tau)\in (0,1]$ is the decay factor that controls the decay rate, with a smaller value indicating faster supervision decay, and $\mathcal{Z}=\sum_{m=1}^{M} \alpha^{\mathbf{L}_\mathbf{s}-\mathbf{s}_m}$ is the normalization constant. HDS compensates for the depth-dependent propagation of anchor perturbations, preventing shallow-layer supervision from dominating the optimization. As shown in Fig. \ref{fig:fig3}(b), this theoretically motivated schedule substantially improves the stability of multi-anchor distillation. The complete derivation of HDS is provided in Appendix \textcolor{red}{\ref{app:C}}.

\subsection{Anomaly-Aware Supervised Refinement}

Although HMAD effectively transfers the multi-scale representations of the teacher model to ADiT, the distilled student is still constrained by the teacher's general feature space. To further enhance its anomaly-discriminative capability, we introduce Anomaly-Aware Supervised Refinement (AASR), which injects external anomaly knowledge into the distillation process using annotated anomaly image-mask pairs. Naive mask-supervised fine-tuning may distort the feature distribution inherited from the teacher model, whereas direct separation of normal and anomalous patches often provides degraded supervision dominated by easy pairs. We therefore mine the nearest normal neighbors of each anomalous patch as hard negatives for targeted separation, while anchoring the learned feature distribution to mitigate representation drift. Specifically, given an image-mask pair $(X,Y)$, where $Y \in \{0,1\}^{H \times W}$ denotes the pixel-level anomaly mask, we aggregate the patch features extracted from multiple student layers and project them into a unified feature space:
\begin{equation}
\label{eq:equ7}
\mathbf{z}_n= \psi \left( [\mathbf{f}_{\mathbf{s},1}^{\mathtiny{\mathrm{Patch}}}\mathsmall{(n)}, \mathbf{f}_{\mathbf{s},2}^{\mathtiny{\mathrm{Patch}}}\mathsmall{(n)}, \cdots, \mathbf{f}_{\mathbf{s},M}^{\mathtiny{\mathrm{Patch}}}\mathsmall{(n)}] \right),
\end{equation}
where $[\cdot,\cdot]$ denotes the concatenation function, and $\psi(\cdot): \mathbb{R}^{M\mathrm{C}_{\mathbf{s}}} \rightarrow \mathbb{R}^{\mathrm{C}_{\mathbf{z}}}$ denotes the projection head. Unlike HMAD, which performs layer-wise distillation, AASR projects multi-layer features into a unified feature space to encourage consistent anomaly-discriminative representations across different layers. Let $\mathcal{P}_n= \{n \mid Y_{(n)}=0\}$ and $\mathcal{P}_{a}= \{a \mid Y_{(a)}=1\}$ denote the normal and anomalous patch sets, respectively. For each anomalous patch $a \in \mathcal{P}_a$, we retrieve its top-$K$ nearest normal patches:
\begin{equation}
\label{eq:equ8}
\mathcal{T}_{a}^{K} = \mathrm{arg \: TopK}_{n \in \mathcal{P}_n}(\mathsmall{S}_{a,n}), 
\end{equation}
where $\mathsmall{S}_{a,n}=\cos(\mathbf{z}_{a},\mathbf{z}_{n})$ denotes the cosine similarity score between the corresponding patch pair. For all anomalous patches in an image, AASR penalizes their similarity to the nearest normal patches, thereby separating anomalous representations from the normal feature manifold. The AASR loss is formulated as:
\begin{equation}
\label{eq:equ9}
\mathcal{L}_{\mathtiny{\mathrm{AASR}}} = \frac{1}{|\mathcal{P}_a|} \sum_{a\in\mathcal{P}_a} \left[ \frac{1}{|\mathcal{T}_a^K|}\sum_{n\in \mathcal{T}_a^K} \mathsmall{S}_{a,n} \right]_+,
\end{equation}
where $[x]_+ = \max(x,0)$ filters out well-separated anomalous patches with negative similarities. $\mathcal{L}_{\mathtiny{\mathrm{AASR}}}$ enhances the model's ability to distinguish normal and anomalous concepts, but may also induce feature distribution drift and weaken its general representation. To mitigate this issue, we incorporate HMAD into the refinement process and formulate the overall optimization objective as:
\begin{equation}
\label{eq:equ10}
\mathcal{L}_{\mathtiny{\mathrm{Total}}} = \mathcal{L}_{\mathtiny{\mathrm{HMAD}}} + \lambda_{\mathtiny{\mathrm{AASR}}}\mathcal{L}_{\mathtiny{\mathrm{AASR}}},
\end{equation}
where $\lambda_{\mathtiny{\mathrm{AASR}}}$ denotes the refinement loss weight. The joint optimization objective anchors the feature distribution while injecting abundant anomaly knowledge, thereby enhancing the model's anomaly-discriminative capability without compromising its general representations.

\begin{table*}[t]
  \centering
  \renewcommand\arraystretch{1.0}
  \setlength{\tabcolsep}{4.15mm}
  \small
    \begin{tabular}{l|ccccccc}
    \toprule
    Model Name & \multicolumn{1}{c}{Layers} & \multicolumn{1}{c}{Channels} & \multicolumn{1}{c}{Heads} & \multicolumn{1}{c}{FFN Ratio} & \multicolumn{1}{c}{Params (M) $\downarrow$} & \multicolumn{1}{c}{FLOPs (G) $\downarrow$} & $\text{FPS}_{\text{(GPU/CPU)}}$ $\uparrow$ \\
    \midrule
    ADiT-Small & 12    & 144   & 3     & 4     & 3.12  & 13.72 & 187.76 / 35.53 \\
    ADiT-Base & 12    & 192   & 3     & 4     & 5.49  & 21.02 & 182.61 / 28.60 \\
    ADiT-Large & 12    & 256   & 4     & 4     & 9.68  & 32.89 & 179.91 / 25.87 \\
    \bottomrule
    \end{tabular}%
  \caption{Detailed configurations of the ADiT family, with FLOPs and FPS evaluated at an input resolution of $512 \times 512$.}
  \label{tab:table1}%
  \vspace{-0.1cm}
\end{table*}%

\textbf{Training Strategy.} We train our models from scratch using a two-stage process. First, we perform large-scale pretraining using HMAD, as defined in Eq.~\eqref{eq:equ6}, enabling the models to learn general visual representations. Then, we fine-tune the models with our joint refinement objective, as defined in Eq.~\eqref{eq:equ10}, to enhance their anomaly-discriminative capability. This two-stage strategy enables a progressive transition from general representation learning to anomaly-guided refinement, yielding more robust ADiT models.

\textbf{Discussion of Contrastive Learning.} Contrastive learning (CL) is a commonly used technique for pretraining and model fine-tuning. For anomaly detection, we adopt the formulation proposed by~\cite{yao2026adpretrain}:
\begin{equation}
\label{eq:equ11}
\begin{aligned}
&\mathcal{L}_{\mathtiny{\mathrm{CL}}}=-\frac{1}{|\mathcal{P}_n|}\sum_{n\in\mathcal{P}_n}\log\frac{\exp\left(\mathrm{sim}(\mathbf{z}_{n},\mathbf{z}_{n}') \right)}{ \sum_{a\in\mathcal{P}_a} \exp\left(\mathrm{sim}(\mathbf{z}_{n},\mathbf{z}_{a}) \right) } \\
=&\frac{1}{|\mathcal{P}_n|}\sum_{n\in\mathcal{P}_n}\left [ \log \sum_{a\in\mathcal{P}_a} \exp \big( \underbrace{\mathrm{sim}(\mathbf{z}_{n},\mathbf{z}_{a}) }_{\text{\fontsize{6}{6}\selectfont analogous to AASR}} \big ) -\underbrace{\mathrm{sim}(\mathbf{z}_{n},\mathbf{z}_{n}')}_{\text{\fontsize{6}{6}\selectfont attraction term}} \right ].
\end{aligned}
\end{equation}
Similar to our joint refinement objective, it optimizes the separation between normal and anomalous patches while enhancing the compactness between $\mathbf{z}_n$ and its normal variant $\mathbf{z}_n'$. However, prior works~\citep{reiss2023mean, yao2026adpretrain} have demonstrated that a standard positive-pair attraction term fails to prevent drift in the normal feature distribution, which may lead to performance degradation. In contrast, our refinement objective replaces the attraction term with a stronger distillation regularizer to anchor the feature distribution and mitigate potential representation degradation, while employing top-$K$ hard-negative mining to enhance anomaly discriminability. In this sense, our method can be regarded as a distillation variant of contrastive learning, improving both training robustness and anomaly discriminability.

\subsection{ADiT}

The ADiT family is built upon the Vision Transformer architecture~\citep{dosovitskiy2021an}. Each input image is partitioned into 16$\times$16 patches for token embedding, and Rotary Position Embedding (RoPE)~\citep{su2024roformer} is adopted to enhance resolution adaptability. ADiT consists of three variants: ADiT-Small, ADiT-Base, and ADiT-Large, with their detailed configurations summarized in Table~\ref{tab:table1}. Specifically, ADiT-Small is designed for extremely lightweight deployment, ADiT-Base provides a favorable trade-off between performance and computational efficiency, and ADiT-Large serves as our best-performing variant, aiming to match the performance of large-scale pretrained models. Notably, ADiT-Large still has only half the parameters of the lightweight DINOv3 ViT-S model~\citep{simeoni2025dinov3}, while maintaining low computational overhead.

\subsection{Anomaly Detection}

We evaluate ADiT using two anomaly detection methods: retrieval-based and reconstruction-based approaches. \textbf{Retrieval.} We follow the hierarchical retrieval pipeline proposed by~\citet{zhang2026trainingnecessary}. Given a normal image set $\mathcal{I}_{n}$ that may contain multiple categories, we first use the $\mathrm{CLS}$ token of the query image to retrieve a subset of the most similar normal images, denoted as $\mathcal{I}_{R}$. We then perform multi-scale patch-level retrieval for the query image using $\mathcal{I}_{R}$, and construct the anomaly map from the patch-level nearest-neighbor similarity scores. Since the retrieved subset $\mathcal{I}_{R}$ has a fixed size and image-level retrieval incurs negligible computational overhead, this method maintains relatively stable computational cost as the size of $\mathcal{I}_{n}$ varies. This method is training-free, making it well suited for data-limited scenarios. Notably, we do not use any positional priors \citep{zhang2026trainingnecessary} during retrieval to preserve inference efficiency. \textbf{Reconstruction.} We adopt an encoder-decoder architecture to reconstruct multiple intermediate layers of ADiT, inspired by Dinomaly~\citep{guo2025dinomaly}. The reconstruction errors from different layers are then aggregated for anomaly detection. We use the Soft Mining Loss proposed by~\cite{luo2025exploring} to encourage the model to focus on challenging regions.

\begin{table*}[t]
  \centering
  \renewcommand\arraystretch{0.97}
  \setlength{\tabcolsep}{1.2mm}
  \resizebox{\linewidth}{!}{
    \begin{tabular}{l|l|ccc|cccc|cccc|cccc}
    \toprule
    \multicolumn{1}{l|}{\multirow{2}[2]{*}{Method}} & \multirow{2}[2]{*}{Backbone} & \multicolumn{1}{c}{\multirow{2}[2]{*}{\makecell{Params \\(M) $\downarrow$}}} & \multicolumn{1}{c}{\multirow{2}[2]{*}{\makecell{FLOPs\\(G) $\downarrow$}}} & \multicolumn{1}{c|}{\multirow{2}[2]{*}{FPS $\uparrow$}} & \multicolumn{4}{c|}{MVTec-AD} & \multicolumn{4}{c|}{VisA} & \multicolumn{4}{c}{Real-IAD} \\
\cmidrule{6-17}          & \multicolumn{1}{r|}{} &       &       &       & \multicolumn{1}{c}{I-AUC} & \multicolumn{1}{c}{P-AUC} & \multicolumn{1}{c}{P-AP} & \multicolumn{1}{c|}{PRO} & \multicolumn{1}{c}{I-AUC} & \multicolumn{1}{c}{P-AUC} & \multicolumn{1}{c}{P-AP} & \multicolumn{1}{c|}{PRO} & \multicolumn{1}{c}{I-AUC} & \multicolumn{1}{c}{P-AUC} & \multicolumn{1}{c}{P-AP} & \multicolumn{1}{c}{PRO} \\
    \midrule
    \multicolumn{1}{l|}{UniAD} & EffiNet-B4 & 27.1  & 5.3   & 87.9  & 96.5  & 96.8  & 43.4  & 90.7  & 88.8  & 98.3  & 33.7  & 85.5  & 83.0    & 97.3  & 21.1  & 86.7 \\
    \multicolumn{1}{l|}{MambaAD} & ResNet34 & 25.7  & 16.5  & 55.8  & 98.6  & 97.7  & 56.3  & 93.1  & 94.3  & 98.5  & 39.4  & 91.0   & 86.3  & 98.5  & 33.0    & 90.5 \\
    \multicolumn{1}{l|}{ViTAD} & DINOv2 {\fontsize{8}{8}\selectfont (ViT-S)} & 38.6  & 21.4  & 128.3 & 98.3  & 97.7  & 55.3  & 91.4  & 90.5  & 98.2  & 36.6  & 85.1  & 82.7  & 97.2  & 24.3  & 84.8 \\
    \multicolumn{1}{l|}{SimpleNet} & WRN50 & 72.8  & 24.6  & 118.4 & 95.3  & 96.9  & 45.9  & 86.5  & 87.2  & 96.8  & 34.7  & 81.4  & 57.2  & 75.7  & 2.8   & 39.0 \\
    \multicolumn{1}{l|}{Dinomaly} & DINOv2-R & 148.0   & 228.4 & 72.8  & \underline{99.6}  & 98.4  & 69.3  & 94.8  & \underline{98.7}  & 98.7  & 53.2  & 94.5  & 89.3  & 98.8  & 42.8  & 93.9 \\
    \multicolumn{1}{l|}{INP-Former} & DINOv2-R & 155.1 & 215.2 & 74.7  & \textbf{99.7}  & 98.5  & 71.0    & 94.9  & \textbf{98.9}  & 98.9  & 51.2  & 94.4  & 90.5  & 99.0   & 47.5  & 95.0 \\
    \multicolumn{1}{l|}{$^\dagger$RAD} & DINOv3 {\fontsize{8}{8}\selectfont (ViT-B)} & 85.7  & $^*$1326.1 & $^*$4.9  & \underline{99.6}  & 98.5  & \underline{75.6}  & 94.9  & 97.5  & \underline{99.1}  & 55.3  & 94.6  & \textbf{92.0}   & \underline{99.1}  & \textbf{53.7}  & \textbf{96.1} \\
    \midrule
    \multicolumn{1}{c|}{\multirow{6}[1]{*}{$^\dagger$Retrieval}} & \textcolor{gray!80}{DINOv3 {\fontsize{8}{8}\selectfont (ViT-S)}} & \textcolor{gray!80}{21.6}  & \textcolor{gray!80}{547.1} & \textcolor{gray!80}{45.2}  & \textcolor{gray!80}{98.9}  & \textcolor{gray!80}{98.4}  & \textcolor{gray!80}{72.5}  & \textcolor{gray!80}{95.9}  & \textcolor{gray!80}{94.1}  & \textcolor{gray!80}{99.0}  & \textcolor{gray!80}{52.0}    & \textcolor{gray!80}{94.5}  & \textcolor{gray!80}{89.5}  & \textcolor{gray!80}{99.0}    & \textcolor{gray!80}{48.9}  & \textcolor{gray!80}{95.8} \\
          & \textcolor{gray!80}{DINOv3 {\fontsize{8}{8}\selectfont (ViT-B)}} & \textcolor{gray!80}{85.7}  & \textcolor{gray!80}{1181.6} & \textcolor{gray!80}{20.2}  & \textcolor{gray!80}{99.5}  & \textcolor{gray!80}{\underline{98.7}}  & \textcolor{gray!80}{75.5}  & \textcolor{gray!80}{\underline{96.6}}  & \textcolor{gray!80}{96.9}  & \textcolor{gray!80}{\textbf{99.2}}  & \textcolor{gray!80}{53.7}  & \textcolor{gray!80}{95.1}  & \textcolor{gray!80}{\underline{91.1}}  & \textcolor{gray!80}{\underline{99.1}}  & \textcolor{gray!80}{52.0}    & \textcolor{gray!80}{\underline{96.0}} \\
          & \textcolor{gray!80}{DINOv3 {\fontsize{8}{8}\selectfont (ViT-L)}} & \textcolor{gray!80}{303.2} & \textcolor{gray!80}{1653.1} & \textcolor{gray!80}{12.7}  & \textcolor{gray!80}{99.5}  & \textcolor{gray!80}{98.6}  & \textcolor{gray!80}{74.8}  & \textcolor{gray!80}{\textbf{96.8}}  & \textcolor{gray!80}{94.8}  & \textcolor{gray!80}{\underline{99.1}}  & \textcolor{gray!80}{51.0}    & \textcolor{gray!80}{95.2}  & \textcolor{gray!80}{\underline{91.1}}  & \textcolor{gray!80}{\textbf{99.2}}  & \textcolor{gray!80}{52.4}  & \textcolor{gray!80}{95.9} \\
          
          & \multicolumn{1}{l|}{\cellcolor{gray!15}ADiT-Small} & \cellcolor{gray!15}3.1   & \cellcolor{gray!15}194.9 & \cellcolor{gray!15}85.7  & \cellcolor{gray!15}98.9  & \cellcolor{gray!15}98.5  & \cellcolor{gray!15}74.1  & \cellcolor{gray!15}96.2  & \cellcolor{gray!15}95.8  & \cellcolor{gray!15}\underline{99.1}  & \cellcolor{gray!15}54.7  & \cellcolor{gray!15}95.0    & \cellcolor{gray!15}89.4  & \cellcolor{gray!15}99.0    & \cellcolor{gray!15}48.8  & \cellcolor{gray!15}95.8 \\
          & \multicolumn{1}{l|}{\cellcolor{gray!15}ADiT-Base} & \cellcolor{gray!15}5.5   & \cellcolor{gray!15}262.6 & \cellcolor{gray!15}72.6  & \cellcolor{gray!15}99.2  & \cellcolor{gray!15}98.5  & \cellcolor{gray!15}74.6  & \cellcolor{gray!15}96.2  & \cellcolor{gray!15}95.7  & \cellcolor{gray!15}99.0    & \cellcolor{gray!15}56.0    & \cellcolor{gray!15}94.9  & \cellcolor{gray!15}89.5  & \cellcolor{gray!15}99.0    & \cellcolor{gray!15}51.8  & \cellcolor{gray!15}95.9 \\
          & \multicolumn{1}{l|}{\cellcolor{gray!15}ADiT-Large} & \cellcolor{gray!15}9.7   & \cellcolor{gray!15}355.0  & \cellcolor{gray!15}68.4  & \cellcolor{gray!15}99.3  & \cellcolor{gray!15}98.6  & \cellcolor{gray!15}\textbf{75.8}  & \cellcolor{gray!15}\underline{96.6}  & \cellcolor{gray!15}96.9  & \cellcolor{gray!15}\underline{99.1}  & \cellcolor{gray!15}\textbf{58.7}  & \cellcolor{gray!15}95.1  & \cellcolor{gray!15}89.9  & \cellcolor{gray!15}\underline{99.1}  & \cellcolor{gray!15}\underline{53.0}    & \cellcolor{gray!15}\underline{96.0} \\
    \midrule
    \multicolumn{1}{c|}{\multirow{6}[2]{*}{Recon.}} & \textcolor{gray!80}{DINOv3 {\fontsize{8}{8}\selectfont (ViT-S)}} & \textcolor{gray!80}{36.9}  & \textcolor{gray!80}{84.6}  & \textcolor{gray!80}{98.6}  & \textcolor{gray!80}{99.3}  & \textcolor{gray!80}{98.5}  & \textcolor{gray!80}{69.9}  & \textcolor{gray!80}{95.3}  & \textcolor{gray!80}{96.8}  & \textcolor{gray!80}{98.8}  & \textcolor{gray!80}{53.5}  & \textcolor{gray!80}{94.6}  & \textcolor{gray!80}{86.4}  & \textcolor{gray!80}{98.5}  & \textcolor{gray!80}{40.1}  & \textcolor{gray!80}{94.1} \\
          & \textcolor{gray!80}{DINOv3 {\fontsize{8}{8}\selectfont (ViT-B)}} & \textcolor{gray!80}{145.7} & \textcolor{gray!80}{302.5} & \textcolor{gray!80}{62.4}  & \textcolor{gray!80}{\underline{99.6}}  & \textcolor{gray!80}{98.6}  & \textcolor{gray!80}{70.7}  & \textcolor{gray!80}{95.9}  & \textcolor{gray!80}{98.4}  & \textcolor{gray!80}{\underline{99.1}}  & \textcolor{gray!80}{53.9}  & \textcolor{gray!80}{95.2}  & \textcolor{gray!80}{89.1}  & \textcolor{gray!80}{99.0}    & \textcolor{gray!80}{44.9}  & \textcolor{gray!80}{95.1} \\
          & \textcolor{gray!80}{DINOv3 {\fontsize{8}{8}\selectfont (ViT-L)}} & \textcolor{gray!80}{409.4} & \textcolor{gray!80}{794.0}   & \textcolor{gray!80}{30.8}  & \textcolor{gray!80}{\textbf{99.7}}  & \textcolor{gray!80}{\textbf{98.8}}  & \textcolor{gray!80}{71.5}  & \textcolor{gray!80}{96.0}    & \textcolor{gray!80}{98.6}  & \textcolor{gray!80}{\textbf{99.2}}  & \textcolor{gray!80}{54.0}    & \textcolor{gray!80}{\textbf{95.7}}  & \textcolor{gray!80}{89.0}    & \textcolor{gray!80}{\underline{99.1}}  & \textcolor{gray!80}{45.3}  & \textcolor{gray!80}{94.9} \\
          
          & \multicolumn{1}{l|}{\cellcolor{gray!15}ADiT-Small} & \cellcolor{gray!15}5.4   & \cellcolor{gray!15}16.1  & \cellcolor{gray!15}130.0   & \cellcolor{gray!15}99.0    & \cellcolor{gray!15}98.4  & \cellcolor{gray!15}66.9  & \cellcolor{gray!15}95.0   & \cellcolor{gray!15}96.6  & \cellcolor{gray!15}98.7  & \cellcolor{gray!15}51.5  & \cellcolor{gray!15}94.1  & \cellcolor{gray!15}86.4  & \cellcolor{gray!15}98.4  & \cellcolor{gray!15}38.0    & \cellcolor{gray!15}93.6 \\
          & \multicolumn{1}{l|}{\cellcolor{gray!15}ADiT-Base} & \cellcolor{gray!15}9.4   & \cellcolor{gray!15}25.6  & \cellcolor{gray!15}123.5 & \cellcolor{gray!15}99.2  & \cellcolor{gray!15}\underline{98.7}  & \cellcolor{gray!15}70.3  & \cellcolor{gray!15}96.0    & \cellcolor{gray!15}97.2  & \cellcolor{gray!15}\underline{99.1}  & \cellcolor{gray!15}55.4  & \cellcolor{gray!15}95.1  & \cellcolor{gray!15}87.3  & \cellcolor{gray!15}98.8  & \cellcolor{gray!15}41.9  & \cellcolor{gray!15}94.8 \\
          & \multicolumn{1}{l|}{\cellcolor{gray!15}ADiT-Large} & \cellcolor{gray!15}16.6  & \cellcolor{gray!15}41.6  & \cellcolor{gray!15}118.6 & \cellcolor{gray!15}99.5  & \cellcolor{gray!15}\underline{98.7}  & \cellcolor{gray!15}71.4  & \cellcolor{gray!15}95.8  & \cellcolor{gray!15}97.8  & \cellcolor{gray!15}\textbf{99.2}  & \cellcolor{gray!15}\underline{57.5}  & \cellcolor{gray!15}\underline{95.4}  & \cellcolor{gray!15}88.1  & \cellcolor{gray!15}98.9  & \cellcolor{gray!15}45.2  & \cellcolor{gray!15}95.2 \\
    \bottomrule
    \end{tabular}%
 }
  \caption{Performance in the multi-class setting. $^\dagger$ denotes training-free anomaly detection methods, and $^*$ indicates computational efficiency metrics averaged across datasets.}
  \label{tab:table2}%
\end{table*}%

\section{Experiments}

\textbf{Datasets.} We train ADiT on ImageNet-1K~\citep{deng2009imagenet}, DTD~\citep{cimpoi2014describing}, and five large-scale anomaly detection datasets: 3CAD~\citep{yang20253cad}, M2AD~\citep{cao2026visual}, MANTA~\citep{fan2025manta}, ReinAD~\citep{wang2026reinad}, and Real-IAD Variety~\citep{zhu2026real}. These datasets span diverse domains, such as natural images, consumer electronics, mechanical components, agriculture, and pharmaceutical products, comprising 2.38M images in total, including 263K anomaly image-mask pairs. Such large-scale and diverse training data provide ADiT with rich anomaly knowledge. To evaluate ADiT, we use industrial anomaly detection benchmarks, including MVTec-AD~\citep{bergmann2019mvtec}, VisA~\citep{zou2022spot}, and Real-IAD~\citep{wang2024real}, as well as the medical anomaly detection benchmark BMAD~\citep{bao2024bmad}, which includes Brain MRI, Liver CT, and Retinal OCT images. As stated in the Real-IAD Variety paper~\citep{zhu2026real}, Real-IAD Variety and Real-IAD are independent datasets with no substantive overlap. We further verify that none of the training samples appears in any evaluation set. Our framework uses external anomaly supervision to improve the practical trade-off between performance and efficiency of compact models, and comparisons with existing detectors are intended to characterize this trade-off rather than establish superior accuracy under identical training conditions.

\noindent \textbf{Implementation Details.} For HMAD, we use a frozen DINOv3 ViT-B~\citep{simeoni2025dinov3} as the teacher model and set distillation anchors at layers $\{3,6,9,12\}$, which are aligned with the ADiT layers at the same depths. We set $\lambda_{\mathrm{CLS}}$ and $\lambda_{\mathrm{Patch}}$ to 0.2 and 0.8, respectively, and use a decay factor $\alpha$ of 0.9. During pretraining, images are resized to $224 \times 224$. We train the student for 100 epochs using the LARS optimizer~\citep{you2017large} with a batch size of 1,536. During refinement fine-tuning, we use only anomalous images and resize them to $512 \times 512$. The model is trained for 10 epochs with a batch size of 512 using the Adam optimizer~\citep{kingma2014adam}. For AASR, we set $K=4$ and $\lambda_{\mathtiny{\mathrm{AASR}}}=0.25$. For downstream anomaly detection, we retain and freeze only the ADiT parameters, with all images resized to $512 \times 512$ without center cropping. For the retrieval-based method, we set the retrieved image subset size $|\mathcal{I}_{R}|$ to 150; for the reconstruction-based method, we reconstruct intermediate ADiT features from layers 3 to 10.

\noindent \textbf{Metrics.} We report image-level AUROC (I-AUC) to evaluate anomaly detection performance. For pixel-level anomaly localization, we use Pixel-AUROC (P-AUC), average precision (P-AP), and Per Region Overlap (PRO) metrics. Following~\citet{zhang2026trainingnecessary}, the parameter counts reported for retrieval-based methods include only the backbone parameters. FPS is measured with a batch size of~1 on an NVIDIA RTX 5090 GPU and an Intel(R) Xeon(R) Platinum 8470Q CPU. All experiments are implemented in PyTorch without additional acceleration techniques.

\begin{table*}[t]
  \centering
  \renewcommand\arraystretch{0.95}
  \setlength{\tabcolsep}{1.7mm}
  \small
    \begin{tabular}{l|l|ccc|ccc|ccc|ccc}
    \toprule
    \multicolumn{1}{l|}{\multirow{2}[2]{*}{Method}} & \multirow{2}[2]{*}{Backbone} & \multicolumn{1}{r}{\multirow{2}[2]{*}{\makecell{Params \\(M) $\downarrow$}}} & \multicolumn{1}{c}{\multirow{2}[2]{*}{\makecell{FLOPs\\(G) $\downarrow$}}} & \multicolumn{1}{c|}{\multirow{2}[2]{*}{FPS $\uparrow$}} & \multicolumn{3}{c|}{MVTec-AD} & \multicolumn{3}{c|}{VisA} & \multicolumn{3}{c}{Real-IAD} \\
\cmidrule{6-14}          & \multicolumn{1}{c|}{} &       &       &       & \multicolumn{1}{c}{I-AUC} & \multicolumn{1}{c}{P-AP} & \multicolumn{1}{c|}{PRO} & \multicolumn{1}{c}{I-AUC} & \multicolumn{1}{c}{P-AP} & \multicolumn{1}{c|}{PRO} & \multicolumn{1}{c}{I-AUC} & \multicolumn{1}{c}{P-AP} & \multicolumn{1}{c}{PRO} \\
    \midrule
    \multicolumn{1}{l|}{EfficientAD} & PDN-M & 20.7  & 235.4 & 280.3 & 99.1  & 67.2  & 85.3  & 98.1  & 41.6  & 83.8  & 90.3  & 15.3  & 87.7 \\
    \multicolumn{1}{l|}{SimpleNet} & WRN50 & 72.8  & 24.6  & 118.4 & \underline{99.6}  & 54.8  & 90.0   & 96.8  & 36.3  & 88.7  & 88.5  & \multicolumn{1}{c}{--} & 84.6 \\
    \multicolumn{1}{l|}{$^\dagger$ADPretrain} & DINOv2 {\fontsize{7}{7}\selectfont (ViT-L)} & 375.7 & $^*$271.4 & $^*$68.3  &99.0   & 54.2  &  88.4 & 94.0 & 39.6 & 85.1 & 88.2 & 23.1 & 90.4 \\
    
    \multicolumn{1}{l|}{Dinomaly} & DINOv2-R & 148.0   & 228.4 & 72.8  & \textbf{99.7}  & 68.9  & 95.0    & \textbf{98.9}  & 50.7  & 95.1  & \underline{92.0}    & 45.2  & 95.1 \\
    \multicolumn{1}{l|}{INP-Former} & DINOv2-R & 155.1 & 215.2 & 74.7  & \textbf{99.7}  & 70.2  & 95.4  & 98.5  & 49.2  & 93.8  & \textbf{92.1}  & 48.1  & 95.6 \\
    \multicolumn{1}{l|}{$^\dagger$RAD} & DINOv3 {\fontsize{7}{7}\selectfont (ViT-B)} & 85.7  & $^*$1326.1 & $^*$4.9  & 99.5  & 75.6  & 96.2  & 97.5  & 55.2  & 95.2  & \textbf{92.1}  & \underline{52.5}  & \underline{96.5} \\
    \midrule
    \multicolumn{1}{c|}{\multirow{3}[1]{*}{$^\dagger$Retrieval}} & \cellcolor{gray!15}ADiT-Small & \cellcolor{gray!15}3.1   & \cellcolor{gray!15}194.9 & \cellcolor{gray!15}86.4  & \cellcolor{gray!15}98.9  & \cellcolor{gray!15}75.0   & \cellcolor{gray!15}96.3  & \cellcolor{gray!15}95.8  & \cellcolor{gray!15}55.3  & \cellcolor{gray!15}95.1  & \cellcolor{gray!15}89.4  & \cellcolor{gray!15}48.8  & \cellcolor{gray!15}95.8 \\
          & \cellcolor{gray!15}ADiT-Base & \cellcolor{gray!15}5.5   & \cellcolor{gray!15}262.6 & \cellcolor{gray!15}74.5  & \cellcolor{gray!15}99.2  & \cellcolor{gray!15}\underline{75.8}  & \cellcolor{gray!15}96.3  & \cellcolor{gray!15}95.7  & \cellcolor{gray!15}57.0    & \cellcolor{gray!15}95.0    & \cellcolor{gray!15}89.5  & \cellcolor{gray!15}51.9  & \cellcolor{gray!15}95.9 \\
          & \cellcolor{gray!15}ADiT-Large & \cellcolor{gray!15}9.7   & \cellcolor{gray!15}355.0   & \cellcolor{gray!15}70.4  & \cellcolor{gray!15}99.3  & \cellcolor{gray!15}\textbf{77.4}  & \cellcolor{gray!15}\textbf{96.7}  & \cellcolor{gray!15}96.9  & \cellcolor{gray!15}\textbf{59.1}  & \cellcolor{gray!15}95.1  & \cellcolor{gray!15}89.9  & \cellcolor{gray!15}\textbf{53.1}  & \cellcolor{gray!15}96.0 \\
    \midrule
    \multicolumn{1}{c|}{\multirow{3}[1]{*}{Recon.}} & \cellcolor{gray!15}ADiT-Small & \cellcolor{gray!15}5.4   & \cellcolor{gray!15}16.1  & \cellcolor{gray!15}130.0   & \cellcolor{gray!15}99.4  & \cellcolor{gray!15}69.7  & \cellcolor{gray!15}95.8  & \cellcolor{gray!15}98.0    & \cellcolor{gray!15}52.6  & \cellcolor{gray!15}95.1  & \cellcolor{gray!15}90.7  & \cellcolor{gray!15}44.4  & \cellcolor{gray!15}95.8 \\
          & \cellcolor{gray!15}ADiT-Base & \cellcolor{gray!15}9.4   & \cellcolor{gray!15}25.6  & \cellcolor{gray!15}123.5 & \cellcolor{gray!15}99.5  & \cellcolor{gray!15}72.5  & \cellcolor{gray!15}\underline{96.5}  & \cellcolor{gray!15}98.4  & \cellcolor{gray!15}55.5  & \cellcolor{gray!15}\underline{95.7}  & \cellcolor{gray!15}91.4  & \cellcolor{gray!15}46.9  & \cellcolor{gray!15}96.4 \\
          & \cellcolor{gray!15}ADiT-Large & \cellcolor{gray!15}16.6  & \cellcolor{gray!15}41.6  & \cellcolor{gray!15}118.6 & \cellcolor{gray!15}\textbf{99.7}  & \cellcolor{gray!15}72.6  & \cellcolor{gray!15}96.4  & \cellcolor{gray!15}\underline{98.7}  & \cellcolor{gray!15}\underline{58.7}  & \cellcolor{gray!15}\textbf{96.1}  & \cellcolor{gray!15}91.9  & \cellcolor{gray!15}49.1  & \cellcolor{gray!15}\textbf{96.6} \\
    \bottomrule
    \end{tabular}%
    \caption{Performance in the single-class setting. $^\dagger$ denotes training-free anomaly detection methods, and $^*$ indicates computational efficiency metrics averaged across datasets.}
  \label{tab:table3}%
\end{table*}%

\begin{table*}[t]
  \centering
  \renewcommand\arraystretch{0.95}
  \setlength{\tabcolsep}{2.15mm}
  \small
    \begin{tabular}{l|l|ccc|cccc}
    \toprule
    \multicolumn{1}{l|}{Method} & Backbone & \multicolumn{1}{c}{Params (M) $\downarrow$} & \multicolumn{1}{c}{FLOPs (G) $\downarrow$} & \multicolumn{1}{c|}{FPS $\uparrow$} & I-AUC & P-AUC & P-AP  & PRO \\
    \midrule
    \multicolumn{1}{l|}{WinCLIP+} & CLIP {\fontsize{7}{7}\selectfont (ViT-B/16+)} & 208.3 & 674.3 & 37.2  & \multicolumn{1}{c}{95.2} & \multicolumn{1}{c}{96.2} & --     & \multicolumn{1}{c}{89.0} \\
    \multicolumn{1}{l|}{IIPAD} & CLIP {\fontsize{7}{7}\selectfont (ViT-L/14)} & 436.5 & 207.1 & 51.5  & \multicolumn{1}{c}{96.1} & \multicolumn{1}{c}{97.0} & --     & \multicolumn{1}{c}{91.2} \\
    \multicolumn{1}{l|}{AdaptCLIP} & CLIP {\fontsize{7}{7}\selectfont (ViT-L/14)} & 429.7 & 1291.5 & 18.9  & \multicolumn{1}{c}{96.6} & \multicolumn{1}{c}{94.8} & --     & -- \\
    \multicolumn{1}{l|}{AnomalyDINO} & DINOv2 {\fontsize{7}{7}\selectfont (ViT-S)} & 22.0    & 327.4 & 75.7  & \multicolumn{1}{c}{97.7} & \multicolumn{1}{c}{97.2} & --     & \multicolumn{1}{c}{93.4} \\
    \multicolumn{1}{l|}{SubspaceAD} & DINOv2 {\fontsize{7}{7}\selectfont (ViT-G)} & 1137.9 & 4758.1 & 4.4   & \multicolumn{1}{c}{\textbf{98.0}} & \multicolumn{1}{c}{\textbf{97.9}} & --     & \multicolumn{1}{c}{\underline{95.1}} \\
    \midrule
    \multicolumn{1}{c|}{\multirow{1}[3]{*}{Retrieval}} & \cellcolor{gray!15}ADiT-Base & \cellcolor{gray!15}5.5   & \cellcolor{gray!15}111.2 & \cellcolor{gray!15}118.0   & \cellcolor{gray!15}{97.3 $\pm$ 0.2} & \cellcolor{gray!15}{97.6 $\pm$ 0.1} & \cellcolor{gray!15}{\underline{68.9 $\pm$ 0.9}} & \cellcolor{gray!15}{94.6 $\pm$ 0.2} \\
          & \cellcolor{gray!15}ADiT-Large & \cellcolor{gray!15}9.7   & \cellcolor{gray!15}153.1 & \cellcolor{gray!15}112.9 & \cellcolor{gray!15}{\underline{97.9 $\pm$ 0.3}} & \cellcolor{gray!15}{\underline{97.8 $\pm$ 0.1}} & \cellcolor{gray!15}{\textbf{71.7 $\pm$ 0.5}} & \cellcolor{gray!15}{\textbf{95.2 $\pm$ 0.2}} \\
    \bottomrule
    \end{tabular}%
    \caption{Performance in the 4-shot setting on the MVTec-AD dataset. }
  \label{tab:table4}%
\end{table*}%

\begin{table*}[t]
  \centering
  \renewcommand\arraystretch{0.94}
  \setlength{\tabcolsep}{4.4mm}
  \small
    \begin{tabular}{l|ccc|ccc|ccc}
    \toprule
    \multirow{2}[2]{*}{Method} & \multicolumn{3}{c|}{Brain MRI} & \multicolumn{3}{c|}{Liver CT} & \multicolumn{3}{c}{Retinal OCT} \\
\cmidrule{2-10}    \multicolumn{1}{c|}{} & \multicolumn{1}{c}{I-AUC} & \multicolumn{1}{c}{P-AUC} & \multicolumn{1}{c|}{PRO} & \multicolumn{1}{c}{I-AUC} & \multicolumn{1}{c}{P-AUC} & \multicolumn{1}{c|}{PRO} & \multicolumn{1}{c}{I-AUC} & \multicolumn{1}{c}{P-AUC} & \multicolumn{1}{c}{PRO} \\
    \midrule
    RD4AD & 89.45 & 96.45 & \underline{85.86} & 60.38 & 96.01 & 90.29 & 87.77 & 96.18 & 85.62 \\
    DR\AE M & 62.35 & 82.29 & 63.76 & 69.95 & 87.45 & 79.29 & 83.22 & 86.79 & 63.55 \\
    PatchCore & 91.65 & 96.97 & 85.68 & 60.28 & 96.43 & 87.75 & 91.55 & 96.48 & 85.84 \\
    SimpleNet & 82.52 & 94.76 & 78.38 & \underline{72.28} & 97.51 & 91.07 & 76.15 & 77.14 & 49.07 \\
    \midrule
     \multicolumn{1}{c|}{\cellcolor{gray!15}Retrieval} & \cellcolor{gray!15}\textbf{94.80}  & \cellcolor{gray!15}\textbf{98.53} & \cellcolor{gray!15}\textbf{88.77} & \cellcolor{gray!15}68.76 & \cellcolor{gray!15}\underline{98.51} & \cellcolor{gray!15}\textbf{96.10}  & \cellcolor{gray!15}\textbf{93.75} & \cellcolor{gray!15}\textbf{97.14} & \cellcolor{gray!15}\textbf{89.32} \\
     \multicolumn{1}{c|}{\cellcolor{gray!15}Recon.} & \cellcolor{gray!15}\underline{94.04} & \cellcolor{gray!15}\underline{98.03} & \cellcolor{gray!15}85.57 & \cellcolor{gray!15}\textbf{72.42} & \cellcolor{gray!15}\textbf{98.59} & \cellcolor{gray!15}\underline{94.28} & \cellcolor{gray!15}\underline{91.72} & \cellcolor{gray!15}\underline{96.56} & \cellcolor{gray!15}\underline{86.15} \\
    \bottomrule
    \end{tabular}%
    \caption{Medical anomaly detection results (\%) using ADiT-Base as the backbone.}
  \label{tab:table5}%
\end{table*}%

\subsection{Experimental Results}

Tables~\ref{tab:table2} and~\ref{tab:table3} report the anomaly detection results under the multi-class and single-class settings, respectively. For the multi-class setting, we use UniAD~\citep{you2022unified}, MambaAD~\citep{he2024mambaad}, ViTAD~\citep{zhang2025exploring}, SimpleNet~\citep{liu2023simplenet}, Dinomaly~\citep{guo2025dinomaly}, INP-Former~\citep{luo2025exploring}, and the retrieval-based method RAD~\citep{zhang2026trainingnecessary} as baselines. For the single-class setting, we further include the lightweight method EfficientAD~\citep{batzner2024efficientad} and the pretrained representation learning method ADPretrain~\citep{yao2026adpretrain} with PatchCore~\citep{roth2022towards} for comparison. To ensure fairness, we retrain ADPretrain using the same multi-domain anomaly data as ADiT. Across both settings, detectors equipped with ADiT achieve performance competitive with state-of-the-art (SOTA) methods despite using substantially smaller backbones. ADiT is particularly effective for anomaly localization, attaining leading pixel-level results on several benchmarks. Moreover, ADiT generally matches the detection performance of the large-scale foundation model family DINOv3~\citep{simeoni2025dinov3}, while substantially reducing computational overhead. Under the multi-class setting, ADiT-based reconstruction models remain slightly behind large-scale reconstruction models such as Dinomaly and INP-Former. We attribute this gap mainly to limited model capacity. It narrows in the single-class setting, where ADiT performs comparably to larger models. Compared with other lightweight methods, such as ViTAD and EfficientAD, the ADiT-based lightweight pipeline delivers clear performance gains. Notably, the favorable FLOPs and FPS of these methods are largely due to their lower input resolution, typically $256 \times 256$. When the input resolution is increased, we observe a performance drop for these methods, consistent with prior findings~\citep{guo2025dinomaly,luo2025exploring}. In contrast, ADiT exhibits strong resolution scalability, achieving improved performance with higher input resolutions. This makes ADiT better suited for high-precision detection scenarios~\citep{zhang2025towards}, with detailed results provided in Appendix \textcolor{red}{\ref{app:D}}.

Table~\ref{tab:table4} reports the few-shot anomaly detection results, using few-shot methods including WinCLIP+~\citep{jeong2023winclip}, IIPAD~\citep{lv2025one}, AdaptCLIP~\citep{gao2026adaptclip}, AnomalyDINO~\citep{damm2025anomalydino}, and SubspaceAD~\citep{lendering2026subspacead} as baselines. Under the few-shot setting, the ADiT-based retrieval method achieves performance comparable to the SOTA few-shot method SubspaceAD, while providing an approximately 30$\times$ improvement in inference efficiency. Table~\ref{tab:table5} presents the medical anomaly detection results, using RD4AD~\citep{deng2022anomaly}, DR\AE M~\citep{zavrtanik2021draem}, PatchCore~\citep{roth2022towards}, and SimpleNet~\citep{liu2023simplenet} as baselines. ADiT consistently achieves outstanding performance across multiple medical anomaly detection datasets. Notably, it is trained without any images or anomaly knowledge related to medical optical or radiological imaging, demonstrating its strong general representational capability.

\subsection{Ablation Study}

\begin{table*}[t]
  \centering
  \renewcommand\arraystretch{0.9}
  \setlength{\tabcolsep}{1.6mm}
  \small
  \begin{tabular}{l|l|cccc|cccc}
    \toprule
    \multicolumn{1}{c|}{\multirow{2}[2]{*}{Phase}} & \multirow{2}[2]{*}{Setting} & \multicolumn{4}{c|}{MVTec-AD} & \multicolumn{4}{c}{VisA} \\
\cmidrule{3-10}          & \multicolumn{1}{c|}{} & \multicolumn{1}{c}{I-AUC} & \multicolumn{1}{c}{P-AUC} & \multicolumn{1}{c}{P-AP} & \multicolumn{1}{c|}{PRO} & \multicolumn{1}{c}{I-AUC} & \multicolumn{1}{c}{P-AUC} & \multicolumn{1}{c}{P-AP} & \multicolumn{1}{c}{PRO} \\
    \midrule
    \multicolumn{1}{c|}{\multirow{2}[3]{*}{\makecell{Pretrain \\ $\mathsmall{(224 \times 224)}$ }}} & Single Anchor & 96.6  & 97.4  & 63.9  & 90.4  & 88.7  & 96.4  & 40.6  & 84.9 \\
          & Multi-Anchor w/o HDS & 97.5  & 97.6  & 65.3  & 91.5  & 90.3  & 97.1  & 43.5  & 85.5 \\
          & \cellcolor{gray!15}HMAD  & \cellcolor{gray!15}\textbf{98.5}  & \cellcolor{gray!15}\textbf{98.1}  & \cellcolor{gray!15}\textbf{68.9}  & \cellcolor{gray!15}\textbf{93.0}    & \cellcolor{gray!15}\textbf{92.0}   & \cellcolor{gray!15}\textbf{97.7}  & \cellcolor{gray!15}\textbf{45.2}  & \cellcolor{gray!15}\textbf{87.3} \\
    \midrule
    \multicolumn{1}{c|}{\multirow{5}[1]{*}{\makecell{Fine-tune  \\ $\mathsmall{(512 \times 512)}$ }}} & Pretrained Model & 98.5  & 98.1  & 68.9  & 93.0    & 92.0    & 97.7  & 45.2  & 87.3 \\
          & \;+ Contrastive Learning & 98.5\,$\mathtiny{(0.0)}\:\:$  & 97.8\,\textcolor{myred}{$\mathtiny{(0.3\downarrow)}$}  & 66.2\,\textcolor{myred}{$\mathtiny{(2.7\downarrow)}$}  & 91.5\,\textcolor{myred}{$\mathtiny{(1.5\downarrow)}$}  & 91.9\,\textcolor{myred}{$\mathtiny{(0.1\downarrow)}$}  & 97.5\,\textcolor{myred}{$\mathtiny{(0.2\downarrow)}$}  & 42.6\,\textcolor{myred}{$\mathtiny{(2.6\downarrow)}$}  & 91.4\,\textcolor{mygreen}{$\mathtiny{(4.1\uparrow)}$} \\
          & \;+ HMAD & 98.7\,\textcolor{mygreen}{$\mathtiny{(0.2\uparrow)}$}   & 98.3\,\textcolor{mygreen}{$\mathtiny{(0.2\uparrow)}$}  & 72.8\,\textcolor{mygreen}{$\mathtiny{(3.9\uparrow)}$}  & 95.0\,\textcolor{mygreen}{$\mathtiny{(2.0\uparrow)}$}    & 93.6\,\textcolor{mygreen}{$\mathtiny{(1.6\uparrow)}$}  & 98.6\,\textcolor{mygreen}{$\mathtiny{(0.9\uparrow)}$}  & 48.6\,\textcolor{mygreen}{$\mathtiny{(3.4\uparrow)}$}  & 92.7\,\textcolor{mygreen}{$\mathtiny{(5.4\uparrow)}$} \\
          
          & \;+ AASR & 98.8\,\textcolor{mygreen}{$\mathtiny{(0.3\uparrow)}$}  & 98.3\,\textcolor{mygreen}{$\mathtiny{(0.2\uparrow)}$}  & 73.1\,\textcolor{mygreen}{$\mathtiny{(4.2\uparrow)}$}  & 96.0\,\textcolor{mygreen}{$\mathtiny{(3.0\uparrow)}$}   & 95.1\,\textcolor{mygreen}{$\mathtiny{(3.1\uparrow)}$}  & 98.8\,\textcolor{mygreen}{$\mathtiny{(1.1\uparrow)}$}  & 52.7\,\textcolor{mygreen}{$\mathtiny{(7.5\uparrow)}$}  & 94.5\,\textcolor{mygreen}{$\mathtiny{(7.2\uparrow)}$} \\
          
          & \cellcolor{gray!15}{\;+ (HMAD $+$ AASR)} & \cellcolor{gray!15}\textbf{99.2}\,\textcolor{mygreen}{$\mathtiny{(0.7\uparrow)}$}  & \cellcolor{gray!15}\textbf{98.5}\,\textcolor{mygreen}{$\mathtiny{(0.4\uparrow)}$}  & \cellcolor{gray!15}\textbf{74.6}\,\textcolor{mygreen}{$\mathtiny{(5.7\uparrow)}$}  & \cellcolor{gray!15}\textbf{96.2}\,\textcolor{mygreen}{$\mathtiny{(3.2\uparrow)}$}  & \cellcolor{gray!15}\textbf{95.7}\,\textcolor{mygreen}{$\mathtiny{(3.7\uparrow)}$}  & \cellcolor{gray!15}\textbf{99.0}\,\textcolor{mygreen}{$\mathtiny{(1.3\uparrow)}$}   & \cellcolor{gray!15}\textbf{56.0}\,\textcolor{mygreen}{$\mathtiny{(10.8\uparrow)}$}    & \cellcolor{gray!15}\textbf{94.9}\,\textcolor{mygreen}{$\mathtiny{(7.6\uparrow)}$} \\
    \bottomrule
    \end{tabular}%
      \caption{ Ablation study of the proposed training pipeline under the multi-class setting, using ADiT-Base as the backbone.}
  \label{tab:table6}%
\end{table*}%

Table~\ref{tab:table6} reports the ablation results of our proposed training pipeline under the retrieval-based inference paradigm. During pretraining, distillation using only a single anchor at the final layer results in suboptimal performance, as it has limited capability to capture multi-scale anomalies. When multiple anchors are distilled simultaneously without HDS, we observe training collapse across all five runs with different random seeds. Despite repeatedly rolling back to earlier checkpoints to avoid divergence, the final model still exhibits degraded performance. In contrast, training with HDS remains consistently stable. During fine-tuning, applying HMAD at a higher resolution improves the model's fine-grained representation capability, leading to better performance. In addition, AASR introduces rich external anomaly knowledge and yields substantial gains on challenging datasets such as VisA. Combining HMAD and AASR produces the best overall performance. Their effects are complementary: HMAD constrains the student representations to prevent excessive drift from the teacher feature space, whereas AASR pushes anomalous patches away from their nearest normal neighbors to enhance anomaly discriminability. By contrast, contrastive learning may introduce undesirable feature distribution drift, which weakens the pretrained representations and leads to performance degradation. 

\begin{figure}[t]
  \centering
   \includegraphics[width=\linewidth]{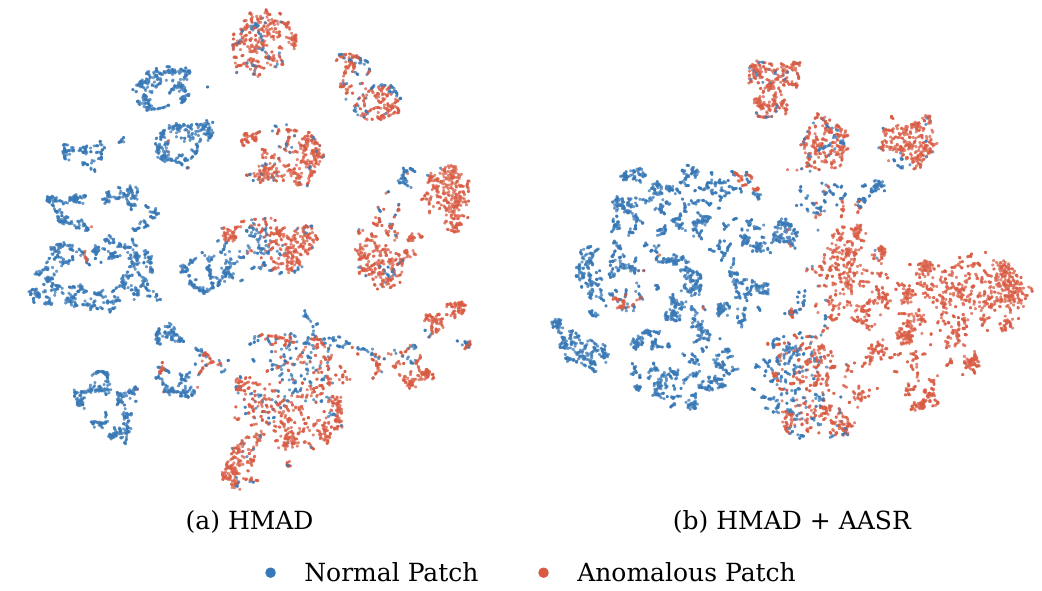}
   \caption{Comparison of t-SNE visualizations for HMAD and HMAD $+$ AASR.}
   \label{fig:fig4}
\end{figure}

\begin{table}[t]
  \centering
  \small
  \renewcommand\arraystretch{0.85}
  \setlength{\tabcolsep}{2.6mm}
    \begin{tabular}{c|cc|cc}
    \toprule
    \multirow{2}[2]{*}{Method} & \multicolumn{2}{c|}{MVTec-AD} & \multicolumn{2}{c}{VisA} \\
\cmidrule{2-5}    \multicolumn{1}{c|}{} & \multicolumn{1}{c}{I-AUC} & \multicolumn{1}{c|}{P-AP} & \multicolumn{1}{c}{I-AUC} & \multicolumn{1}{c}{P-AP} \\
    \midrule
    Focal $+$ Dice & 91.6  & 44.1  & 78.9  & 35.9  \\
    ViTKD & 97.0  & 66.0  & 89.9  & 42.4 \\
    HMAD  & 98.5  & 68.9  & 92.0   & 45.2 \\
    ViTKD $+$ Patch-Con & 97.5  & 67.5  & 90.1  & 42.3 \\
    HMAD $+$ Patch-Con & 98.6  & 70.2  & 92.5  & 44.9  \\
    \cellcolor{gray!15}HMAD $+$ AASR & \cellcolor{gray!15}\textbf{99.2} & \cellcolor{gray!15}\textbf{74.6} & \cellcolor{gray!15}\textbf{95.7} & \cellcolor{gray!15}\textbf{56.0}\\
    \bottomrule
    \end{tabular}%

    \caption{Comparison of different training pipelines.}
  \label{tab:table7}%
\end{table}%

Fig.~\ref{fig:fig4} compares patch representations learned with HMAD and HMAD$+$AASR on VisA. Compared with HMAD only, the refined model exhibits less local mixing and greater overall separation between normal and anomalous patches. This observation suggests that AASR-based refinement improves anomaly discrimination beyond HMAD pretraining.

Table~\ref{tab:table7} compares our pipeline with alternatives based on the knowledge distillation method ViTKD~\citep{yang2024vitkd}, patch-level supervised contrastive learning (Patch-Con), and segmentation supervision (Focal$+$Dice), using the same pretraining data, ADiT-Base backbone, and retrieval-based detector. HMAD consistently outperforms ViTKD on both datasets. Furthermore, combining HMAD with AASR yields the best performance across all reported metrics, outperforming its combination with Patch-Con. These results suggest that the proposed distillation and refinement objectives make more effective use of the available data to learn anomaly-discriminative representations. Additional ablation studies are provided in Appendix \textcolor{red}{\ref{app:D}}.

\section{Conclusion}
In this work, we have established that lightweight backbones can perform on par with large-scale pretrained models on industrial and medical anomaly detection through an anomaly-oriented distillation pipeline. Two findings emerge from our study. First, generic pretraining is both over-provisioned in capacity and misaligned in objective for anomaly detection, a mismatch that HMAD and AASR are designed to resolve. Second, cross-domain anomaly knowledge transfers effectively to unseen object categories and imaging modalities, suggesting that anomaly-related structural cues are broadly transferable. Collectively, these findings challenge the common assumption that scaling up vision encoders is the primary path toward improving anomaly detection. Future work includes extending the pipeline to fully unsupervised settings and exploring language-guided zero-shot anomaly identification through vision-language models.

\bibliography{aaai2027}

\clearpage

\renewcommand*{\thefigure}{S\arabic{figure}}
\renewcommand*{\thetable}{S\arabic{table}}
\renewcommand*{\theequation}{S\arabic{equation}}
\renewcommand*{\thealgorithm}{S\arabic{algorithm}}
\renewcommand\thesection{\Alph{section}}
\setcounter{table}{0}
\setcounter{figure}{0}
\setcounter{equation}{0}
\setcounter{section}{0}
\setcounter{algorithm}{0}

\renewcommand*{\theHtable}{supp.\arabic{table}}
\renewcommand*{\theHfigure}{supp.\arabic{figure}}
\renewcommand*{\theHequation}{supp.\arabic{equation}}
\renewcommand*{\theHsection}{supp.\arabic{section}}

\providecommand*{\theHalgorithm}{}
\renewcommand*{\theHalgorithm}{supp.\arabic{algorithm}}

\appendix
\setcounter{secnumdepth}{1} 

\makeatletter
\renewcommand{\@seccntformat}[1]{\csname the#1\endcsname.\:\:}
\makeatother

\section{Overview}

We organize the supplementary material into the following sections. Appendix \textcolor{red}{\ref{app:B}} provides a detailed description of the training data used for ADiT. Appendix \textcolor{red}{\ref{app:C}} provides a complete derivation of Hierarchical Decayed Supervision (HDS). Appendix \textcolor{red}{\ref{app:D}} presents additional experimental results and parameter sensitivity analyses. Appendix \textcolor{red}{\ref{app:E}} shows qualitative anomaly localization results of ADiT. Appendix \textcolor{red}{\ref{app:F}} reports the per-category metrics.

\section{Training Data}
\label{app:B}

We train ADiT on seven datasets, including the natural image dataset ImageNet-1K~\citep{deng2009imagenet}, the natural texture dataset DTD~\citep{cimpoi2014describing}, and five anomaly detection datasets: 3CAD~\citep{yang20253cad}, M2AD~\citep{cao2026visual}, MANTA~\citep{fan2025manta}, ReinAD~\citep{wang2026reinad}, and Real-IAD Variety~\citep{zhu2026real}. Detailed information on these anomaly detection datasets is provided below:
\begin{itemize}
\item 3CAD is a large-scale dataset for 3C consumer electronics products, comprising 27,039 high-resolution images from eight product categories collected from real-world industrial production lines and covering 47 anomaly types with diverse morphologies. It exhibits substantial diversity in both product appearances and defect patterns, including tiny or hidden defects, irregular anomalous regions, and defective images containing multiple defect instances or multiple anomaly types.
\item M2AD is a large-scale multi-view and multi-illumination visual anomaly detection dataset, comprising 119,880 high-resolution images from 10 object categories captured under 12 synchronized viewpoints and 10 illumination settings. Some anomalous samples exhibit low contrast under complex view-illumination conditions, which helps enhance ADiT's ability to recognize low-contrast and fine-grained anomalies.
\item MANTA is a large-scale multi-view anomaly detection dataset for tiny objects, comprising 137,338 multi-view samples across 38 object categories from five domains: electronics, mechanics, groceries, agriculture, and medicine. Each multi-view sample is captured from five distinct viewpoints, offering rich visual diversity and challenging fine-grained anomaly patterns for tiny-object anomaly detection.
\item ReinAD is a large-scale real-world industrial anomaly detection dataset, comprising 87,084 expert-annotated images from 56 industrial categories and 279 anomaly types. Collected from active production lines, it captures practical inspection challenges such as unaligned normal-anomaly pairs, tiny fine-grained defects, and complex co-occurring anomaly patterns, providing diverse real industrial anomaly knowledge for anomaly detection.
\item Real-IAD Variety is a large-scale and highly diverse industrial anomaly detection dataset, comprising 198,950 high-resolution images across 160 object categories from 28 industrial domains, covering 24 material types, 22 color variations, and 27 defect types. It provides multi-view samples with high-quality pixel-level anomaly annotations and exhibits substantial diversity in object appearances, material properties, defect patterns, spatial distributions, and defect scales, providing rich and diverse anomaly knowledge for learning generalizable anomaly representations.
\end{itemize}
We applied a unified data cleaning procedure to the above datasets, removing low-quality samples, noisy annotations, corrupted files, and other invalid data. The detailed composition of the cleaned training dataset is presented in Table~\ref{tab:tables1}. The training dataset spans natural images, textures, and diverse industrial and manufacturing domains, comprising 2.38M images and 263K annotated anomaly samples, thereby providing a diverse and reliable foundation for learning generalizable anomaly representations.

\begin{table}[t]
  \centering
    \renewcommand\arraystretch{0.9}
   \resizebox{0.97\linewidth}{!}{
   \scriptsize
    \begin{tabular}{cl|l|l|l}
    \toprule
    \multicolumn{1}{c|}{Data Category} & \multicolumn{1}{l|}{Dataset Name} & \multicolumn{1}{l|}{Normal} & \multicolumn{1}{l|}{Anomaly} & \multicolumn{1}{l}{Total} \\
    \midrule
    \multicolumn{1}{c|}{\multirow{2}[3]{*}{\makecell{General \\ Visual Data}}} & \multicolumn{1}{l|}{ImageNet-1K} & 1,281,167 & \multicolumn{1}{c|}{--} & 1,281,167 \\
    \multicolumn{1}{c|}{} & \multicolumn{1}{l|}{DTD} & 5,640 & \multicolumn{1}{c|}{--} & 5,640 \\
    \multicolumn{1}{c|}{} & \multicolumn{1}{l|}{\textbf{Total}} & \textbf{1,286,807} & \multicolumn{1}{c|}{--} & \textbf{1,286,807} \\
    \midrule
    \multicolumn{1}{c|}{\multirow{6}[1]{*}{\makecell{Multi-Domain \\ Anomaly Data}}} & \multicolumn{1}{l|}{3CAD} & 15,577 & 11,462 & 27,039 \\
    \multicolumn{1}{c|}{} & \multicolumn{1}{l|}{M2AD} & 67,988 & 45,941 & 113,929 \\
    \multicolumn{1}{c|}{} & \multicolumn{1}{l|}{MANTA} & 643,605 & 34,224 & 677,829 \\
    \multicolumn{1}{c|}{} & \multicolumn{1}{l|}{ReinAD} & 63,081 & 15,297 & 78,378 \\
    \multicolumn{1}{c|}{} & \multicolumn{1}{l|}{Real-IAD Variety} & 39,905 & 155,810 & 195,715 \\
    \multicolumn{1}{c|}{} & \multicolumn{1}{l|}{\textbf{Total}} & \textbf{830,156} & \textbf{262,734} & \textbf{1,092,890} \\
    \midrule
    \multicolumn{2}{c|}{\textbf{Total}} & \textbf{2,116,963} & \textbf{262,734} & \textbf{2,379,697} \\
    \bottomrule
    \end{tabular}%
    }
    \caption{Composition of the cleaned training data used for ADiT.}
    \vspace{-0.2cm}
  \label{tab:tables1}%
\end{table}%

\begin{table*}[t]
  \centering
  \renewcommand\arraystretch{1.05}
  \setlength{\tabcolsep}{4.6mm}
  \small
    \begin{tabular}{c|c|c|c|cccc}
    \toprule
    \multicolumn{1}{c|}{Method} & Input Resolution & \multicolumn{1}{c|}{FLOPs (G) $\downarrow$} &  $\text{FPS}_{\text{(GPU/CPU)}}$ $\uparrow$  & \multicolumn{1}{c}{I-AUC} & \multicolumn{1}{c}{P-AUC} & \multicolumn{1}{c}{P-AP} & \multicolumn{1}{c}{PRO} \\
    \midrule
    
    \multicolumn{1}{c|}{\multirow{3}[1]{*}{EfficientAD}} & $256\times256$ & 235.4 & 280.3 / 0.30 & 99.1  & 98.0   & 67.2  & 85.3 \\
          & $512\times512$ & 1005.0  & 73.9 / 0.07 & 97.9  & 97.5  & 62.5  & 91.8 \\
          & $768\times768$ & 2313.5 & 32.5 / 0.03 & 96.5  & 93.7  & 54.8  & 86.6 \\
    \midrule
    \multicolumn{1}{c|}{\cellcolor{gray!15}} 
    & \cellcolor{gray!15}$256\times256$ 
    & \cellcolor{gray!15}4.9 
    & \cellcolor{gray!15}135.0 / 40.02 
    & \cellcolor{gray!15}99.1 
    & \cellcolor{gray!15}98.1 
    & \cellcolor{gray!15}65.8 
    & \cellcolor{gray!15}92.9 \\
    
    \multicolumn{1}{c|}{\cellcolor{gray!15}} 
    & \cellcolor{gray!15}$512\times512$ 
    & \cellcolor{gray!15}25.6 
    & \cellcolor{gray!15}123.5 / 20.53 
    & \cellcolor{gray!15}99.5 
    & \cellcolor{gray!15}\textbf{98.9} 
    & \cellcolor{gray!15}72.5 
    & \cellcolor{gray!15}96.5 \\
    
    \multicolumn{1}{c|}{\cellcolor{gray!15}\multirow{-3}[1]{*}{\makecell{Recon. \\ \scriptsize{(ADiT-Base)}}}} 
    & \cellcolor{gray!15}$768\times768$ 
    & \cellcolor{gray!15}80.3 
    & \cellcolor{gray!15}115.0 / 10.06 
    & \cellcolor{gray!15}\textbf{99.7} 
    & \cellcolor{gray!15}98.8 
    & \cellcolor{gray!15}\textbf{73.1} 
    & \cellcolor{gray!15}\textbf{96.7} \\
    \bottomrule
    \end{tabular}%
    \caption{Resolution-scaling comparison between the ADiT-based pipeline and EfficientAD on the MVTec-AD dataset.}
  \label{tab:tables2}%
\end{table*}%

\begin{table*}[t]
    \centering
   \renewcommand\arraystretch{1.05}
   \setlength{\tabcolsep}{2.15mm}
    \small
    \begin{tabular}{c|l|cccc|cccc}
    \toprule
    \multirow{2}[2]{*}{Teacher} & \multirow{2}[2]{*}{Anchors (Teacher $\rightarrow$ Student)} & \multicolumn{4}{c|}{MVTec-AD} & \multicolumn{4}{c}{VisA} \\
\cmidrule{3-10}    \multicolumn{1}{c|}{} & \multicolumn{1}{c|}{} & \multicolumn{1}{c}{I-AUC} & \multicolumn{1}{c}{P-AUC} & \multicolumn{1}{c}{P-AP} & \multicolumn{1}{c|}{PRO} & \multicolumn{1}{c}{I-AUC} & \multicolumn{1}{c}{P-AUC} & \multicolumn{1}{c}{P-AP} & \multicolumn{1}{c}{PRO} \\
    \midrule
    \multirow{4}[2]{*}{DINOv3 ViT-B} & $\text{\{12\}} \rightarrow \text{\{12\}}$ & 98.2  & 98.0    & 66.4  & 93.2  & 90.9  & 98.3  & 45.4  & 90.1 \\
    \multicolumn{1}{c|}{} & $\text{\{6, 12\}} \rightarrow \text{\{6, 12\}}$ & 98.7  & 98.3  & 72.5  & 95.3  & 94.0    & 98.9  & 53.9  & 93.6 \\
    \multicolumn{1}{c|}{} & \cellcolor{gray!15}$\text{\{3, 6, 9, 12\}} \rightarrow \text{\{3, 6, 9, 12\}}$ & \cellcolor{gray!15}\textbf{99.2}  & \cellcolor{gray!15}\textbf{98.5}  & \cellcolor{gray!15}\textbf{74.6}  & \cellcolor{gray!15}96.2  & \cellcolor{gray!15}\textbf{95.7}  & \cellcolor{gray!15}99.0   & \cellcolor{gray!15}\textbf{56.0}   & \cellcolor{gray!15}94.9 \\
    \multicolumn{1}{c|}{} & $\text{\{2, 4, 6, 8, 10, 12\}} \rightarrow \text{\{2, 4, 6, 8, 10, 12\}}$ & 99.1  & \textbf{98.5}  & 74.3  & \textbf{96.3}  & 95.3  & \textbf{99.1}  & 55.2  & \textbf{95.1} \\
    \midrule
    DINOv3 ViT-L & $\text{\{6, 12, 18, 24\}} \rightarrow \text{\{3, 6, 9, 12\}}$ & 99.1  & \textbf{98.5}  & 72.4  & 95.6  & 95.5  & 99.0   & 53.2  & 95.0 \\
    \bottomrule
    \end{tabular}%
    \caption{Comparison of different teacher models and distillation-anchor settings.}
  \label{tab:tables3}%
  \vspace{-0.1cm}
\end{table*}%

\section{Detailed Derivation of HDS}
\label{app:C}

In this section, we provide a detailed derivation of Hierarchical Decayed Supervision (HDS). For a hierarchical student model, the output of each layer can be expressed as:
\begin{equation}
\label{eq:equs1}
\mathbf{f}_{l} = B_{l}(\mathbf{f}_{l-1};\theta_{l}), \quad l=1,2,\cdots,\mathbf{L}_{s},
\end{equation}
where $\mathbf{f}_{l}$ denotes the feature representation at the $l$-th layer; $B_l$ denotes the $l$-th Transformer block; $\theta_l$ denotes the parameters of this block; and $\mathbf{L}_s$ denotes the total number of layers in the student model. For anchor $A_m = (\mathbf{s}_m, \mathbf{t}_m)$, we assume that applying the distillation loss $\mathcal{L}_{\mathtiny{KD}}(A_m)$ induces a small perturbation $\Delta \mathbf{f}_{\mathbf{s}_m}$ at the $\mathbf{s}_m$-th layer. Then, for a subsequent deeper layer $r > \mathbf{s}_m$, its feature representation $\mathbf{f}_r$ is obtained by applying a sequence of layer transformations to $\mathbf{f}_{\mathbf{s}_m}$, which can be expressed as:
\begin{equation}
\label{eq:equs2}
\mathbf{f}_r = \mathbf{F}_{\mathsmall{\mathbf{s}_m \rightarrow r}}(\mathbf{f}_{\mathbf{s}_m}), \quad \mathbf{F}_{\mathsmall{\mathbf{s}_m \rightarrow r}} = B_r \circ B_{r-1} \circ \cdots \circ B_{\mathbf{s}_m+1}.
\end{equation}
Applying a first-order Taylor approximation, the perturbation induced at the $r$-th layer can be approximated as:
\begin{equation}
\label{eq:equs3}
\Delta \mathbf{f}_{r} \approx J_{\mathsmall{\mathbf{s}_m \to r}}\Delta \mathbf{f}_{\mathbf{s}_m},
\end{equation}
where $J_{\mathsmall{\mathbf{s}_m \to r}}$ denotes the Jacobian that maps perturbations from layer $\mathbf{s}_m$ to layer $r$:
\begin{equation}
\label{eq:equs4}
J_{\mathsmall{\mathbf{s}_m \to r}} = \frac{\partial \mathbf{f}_r}{\partial \mathbf{f}_{\mathbf{s}_m}} = \prod_{\mathsmall{l=\mathbf{s}_m+1}}^{r}\frac{\partial B_{\mathsmall{l}}}{\partial \mathbf{f}_{\mathsmall{l-1}}}.
\end{equation}
To examine the magnitude of the perturbation, we take the Euclidean norm of Eq.~\eqref{eq:equs3} and obtain:
\begin{equation}
\label{eq:equs5}
\| \Delta \mathbf{f}_{r}\|  \leq \| J_{\mathsmall{\mathbf{s}_m \to r}}\| \, \| \Delta \mathbf{f}_{\mathbf{s}_m}\| .
\end{equation}
For anchor $A_m$, we consider its cumulative influence on the current layer and all subsequent layers, yielding:
\begin{equation}
\label{eq:equs6}
\sum_{\mathsmall{r=\mathbf{s}_m}}^{\mathbf{L}_s} \left\| \Delta \mathbf{f}_r \right\| \leq \Gamma(\mathbf{s}_m) \left\| \Delta \mathbf{f}_{\mathbf{s}_m} \right\|,
\end{equation}
where $\Gamma(\mathbf{s}_m)$ is defined as the Cumulative Propagation Sensitivity (CPS) function:
\begin{equation}
\label{eq:equs7}
\Gamma(\mathbf{s}_m) = \sum_{\mathsmall{r=\mathbf{s}_m}}^{\mathbf{L}_s} \left\| J_{\mathsmall{\mathbf{s}_m \to r}} \right\|,
\end{equation}
which quantifies both the direct and propagated influences of the current anchor and is closely related to training stability. For the boundary case $r=\mathbf{s}_m$, the mapping $\mathbf{F}_{\mathbf{s}_m \rightarrow \mathbf{s}_m}$ is the identity mapping, and thus $\|J_{\mathbf{s}_m \rightarrow \mathbf{s}_m}\|=1$. Motivated by prior work~\citep{hu2024specformer}, we assume that the local propagation sensitivity of each Transformer block is bounded; that is, there exists $\rho$ such that:
\begin{equation}
\label{eq:equs8}
\left\| \frac{\partial B_l}{\partial \mathbf{f}_{\mathsmall{l-1}}} \right\| \leq \rho.
\end{equation}
To obtain a conservative bound that is non-decreasing with propagation depth, we set $\rho = \max\{1, \rho_{\mathsmall{0}}\}$, where $\rho_{\mathsmall{0}} > 0$ denotes a valid upper bound on the local propagation sensitivity. This relaxation remains valid when $0<\rho_{\mathsmall{0}}<1$. Letting $\rho = \exp(\tau)$, we obtain the following upper bound on the Jacobian norm:
\begin{equation}
\label{eq:equs9}
\| J_{\mathsmall{\mathbf{s}_m \to r}}\| \leq \exp \left (\tau(r-\mathbf{s}_m) \right).
\end{equation}
By summing the perturbation bounds over all affected layers, we obtain a principled upper bound for the CPS function:
\begin{equation}
\label{eq:equs10}
\Gamma(\mathbf{s}_m) \leq C \exp \left(  \tau (\mathbf{L}_s-\mathbf{s}_m) \right),
\end{equation}
where $C>0$ is a coefficient independent of the anchor depth; $\tau \geq 0$ characterizes the non-negative growth rate of cumulative perturbation propagation. To ensure stable training, we aim to make the influence of different anchors approximately balanced, thereby eliminating the effect of depth. Specifically, for the weight $w_m$ of each anchor, we require:
\begin{equation}
\label{eq:equs11}
w_m \propto \exp\left(-\tau (\mathbf{L}_s-\mathbf{s}_m)\right).
\end{equation}
Letting $\alpha = \exp(-\tau) \in (0,1]$, we obtain:
\begin{equation}
\label{eq:equs12}
w_m \propto \alpha^{\mathbf{L}_s-\mathbf{s}_m}.
\end{equation}
Subsequently, a normalization term $\mathcal{Z}=\sum_{m=1}^{M} \alpha^{\mathbf{L}_\mathbf{s}-\mathbf{s}_m}$ is introduced to yield the final balanced weight coefficients for each anchor:
\begin{equation}
\label{eq:equs13}
w_m = \frac{\alpha^{\mathbf{L}_\mathbf{s}-\mathbf{s}_m}}{\mathcal{Z}}.
\end{equation}
This weighting term compensates for the depth-dependent influence of each anchor on the training process, balancing the effective propagated perturbation across anchors and thereby improving the stability of hierarchical representation learning.

\section{More Results}
\label{app:D}

\begin{table*}[t]
  \centering
  \renewcommand\arraystretch{1.05}
   \setlength{\tabcolsep}{6.mm}
    \small
    \begin{tabular}{c|cccc|cccc}
    \toprule
    \multicolumn{1}{c|}{\multirow{2}[2]{*}{$\alpha$}} & \multicolumn{4}{c|}{MVTec-AD} & \multicolumn{4}{c}{VisA} \\
\cmidrule{2-9}          & \multicolumn{1}{c}{I-AUC} & \multicolumn{1}{c}{P-AUC} & \multicolumn{1}{c}{P-AP} & \multicolumn{1}{c|}{PRO} & \multicolumn{1}{c}{I-AUC} & \multicolumn{1}{c}{P-AUC} & \multicolumn{1}{c}{P-AP} & \multicolumn{1}{c}{PRO} \\
    \midrule
    1     & 98.52 & 98.20 & 71.51 & 94.78 & 93.31 & 98.02 & 50.77 & 91.16 \\
    \cellcolor{gray!15}0.9   & \cellcolor{gray!15}\textbf{99.15} & \cellcolor{gray!15}\textbf{98.48} & \cellcolor{gray!15}\textbf{74.56} & \cellcolor{gray!15}\textbf{96.20} & \cellcolor{gray!15}\textbf{95.65} & \cellcolor{gray!15}99.04 & \cellcolor{gray!15}\textbf{56.02} & \cellcolor{gray!15}94.92 \\
    0.8   & 99.06 & 98.39 & 73.84 & 96.06 & 95.64 & \textbf{99.05} & 55.02 & \textbf{95.30} \\
    0.5   & 98.84 & 98.24 & 72.76 & 95.46 & 94.28 & 98.83 & 54.09 & 94.02 \\
    \bottomrule
    \end{tabular}%
    \caption{Ablation study on the decay factor $\alpha$ in HDS.}
  \label{tab:tables4}%
\end{table*}%

This section presents additional experimental results, including resolution-scaling results for ADiT and further ablation studies. By default, we use ADiT-Base as the backbone. Except for the resolution-scaling experiments, we adopt the retrieval-based anomaly detection method under the multi-class setting by default, as this setting provides the most direct evaluation of the quality of the learned representations.

\textit{1) Resolution-Scaling.} Table~\ref{tab:tables2} presents the resolution-scaling results of ADiT-based reconstruction methods and EfficientAD~\citep{batzner2024efficientad}. As the input resolution increases, EfficientAD suffers from performance degradation, which can be attributed to the limited receptive field of CNN architectures, weakening its ability to detect large-scale and global anomalies at higher resolutions. Moreover, the computational cost of EfficientAD increases substantially with input resolution, indicating its limited applicability to high-resolution scenarios. In contrast, the reconstruction models built upon ADiT achieve performance comparable to that of EfficientAD at low resolutions, while their performance consistently improves as the resolution increases, with computational costs remaining manageable. These results demonstrate the strong resolution scalability of ADiT. It is worth noting that the high GPU throughput of EfficientAD largely benefits from extensive low-level optimizations for convolutional operations on modern GPUs. However, on resource-constrained devices such as CPUs, its throughput drops substantially to less than 1 FPS. In contrast, the reconstruction pipeline built upon ADiT-Base still achieves over 20 FPS on the CPU at a resolution of $512 \times 512$. Other computationally heavy methods, such as Dinomaly~\citep{guo2025dinomaly}, also achieve less than 2 FPS on the CPU at the same resolution. These results highlight the strong deployment advantages of ADiT in low-resource computing environments.

\textit{2) Ablation Study on Teacher Models and Anchor Settings.} Table~\ref{tab:tables3} compares the experimental results under different teacher models and distillation-anchor settings. Compared with single-anchor distillation, multi-anchor distillation substantially enhances the model's multi-scale representation capability, thereby improving anomaly detection performance. When using DINOv3 ViT-B~\citep{simeoni2025dinov3} as the teacher model, the four-anchor setting achieves the best overall performance. Moreover, DINOv3 ViT-B yields better results than DINOv3 ViT-L as the teacher, which may be attributed to its more compact feature space being more suitable for knowledge compression.

\begin{table}[t]
  \centering
  \renewcommand\arraystretch{1.0}
   \setlength{\tabcolsep}{4.7mm}
    \small
    \begin{tabular}{c|cccc}
    \toprule
    \multicolumn{1}{c|}{$K$} & \multicolumn{1}{c}{I-AUC} & \multicolumn{1}{c}{P-AUC} & \multicolumn{1}{c}{P-AP} & \multicolumn{1}{c}{PRO} \\
    \midrule
    1     & 98.81 & 98.43 & 73.81 & 95.77 \\
    2     & 99.01 & \textbf{98.50} & 74.25 & 96.19 \\
    \cellcolor{gray!15}4   & \cellcolor{gray!15}\textbf{99.15} & \cellcolor{gray!15}98.48 & \cellcolor{gray!15}\textbf{74.56} & \cellcolor{gray!15}96.20 \\
    8     & 99.10  & 98.40  & 74.52 & \textbf{96.34} \\
    16    & 99.12 & 98.39 & 73.40  & 96.23 \\
    All  &  98.57 & 98.20 & 72.88 &  95.05\\
    \bottomrule
    \end{tabular}%
    \caption{Ablation study on the hard-negative mining size $K$ on the MVTec-AD dataset. "All" denotes the use of all normal patches without hard-negative mining.}
    \vspace{-0.3cm}
  \label{tab:tables5}%
\end{table}%

\begin{figure}[t]
  \centering
   \includegraphics[width=\linewidth]{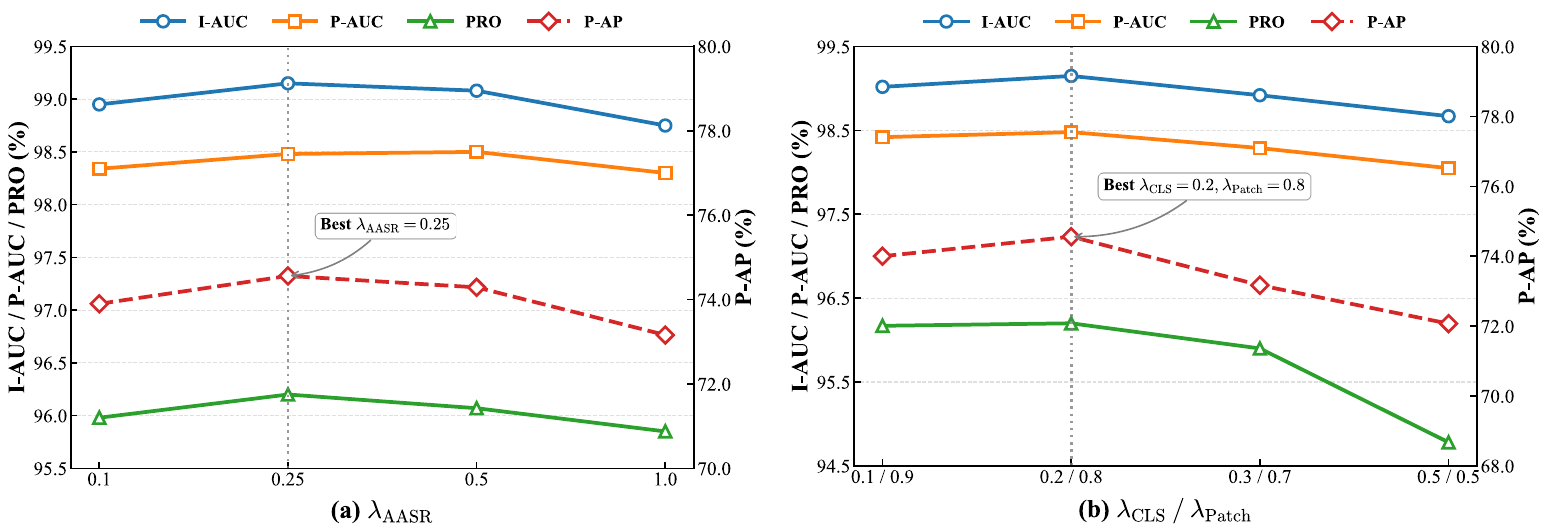}
   \caption{Ablation study of the refinement loss weight (a) and the weighting coefficients of the $\mathrm{CLS}$ and $\mathrm{Patch}$ losses (b) on the MVTec-AD dataset.}
   \label{fig:figs1}
\end{figure}

\textit{3) Ablation Study on the Decay Factor.} Table~\ref{tab:tables4} investigates the effect of the decay factor $\alpha$ in HDS on model performance. When $\alpha=1$, the same supervision weight is assigned to different anchors, which may lead to unstable training and performance degradation. In contrast, a smaller $\alpha$ imposes a faster decay of supervision on lower-level feature representations, which may result in insufficient transfer of multi-scale capabilities. In our implementation, we set $\alpha=0.9$ to achieve a desirable balance.

\textit{4) Ablation Study on the Hard-Negative Mining Size $K$.} Table~\ref{tab:tables5} evaluates the sensitivity of AASR to the hard-negative mining size $K$. A small $K$ considers only a few nearest normal patches, which may provide insufficient supervision for modeling the local normal feature manifold and separating anomalous features from highly confusing normal patches. In contrast, using a large $K$, or even omitting hard-negative mining, introduces more normal patches but may include less effective refinement targets or easy samples, thereby weakening anomaly-discriminative refinement. Thus, we set $K=4$ by default to obtain a favorable balance between effective hard-negative supervision and stable representation refinement.

\textit{5) Ablation Study on Loss Weights.} Fig.~\ref{fig:figs1}(a) investigates the effect of the refinement loss weight $\lambda_{\mathtiny{\mathrm{AASR}}}$ on anomaly detection performance. $\lambda_{\mathtiny{\mathrm{AASR}}}$ controls the strength of feature separation in AASR. A small value provides insufficient anomaly-specific supervision, limiting the injection of external anomaly knowledge into the learned representations. In contrast, an excessively large value may overemphasize anomaly separation, causing feature distribution drift and weakening the general representation capability. Therefore, we set $\lambda_{\mathtiny{\mathrm{AASR}}}=0.25$ to achieve a desirable balance between anomaly-discriminative refinement and general knowledge preservation. Fig. \ref{fig:figs1}(b) further presents the ablation results of the weighting coefficients for the $\mathrm{CLS}$ and $\mathrm{Patch}$ losses. The $\mathrm{CLS}$ loss mainly facilitates the transfer of global semantic representations, while the $\mathrm{Patch}$ loss encourages local representation alignment. In our implementation, we set $\lambda_{\mathrm{CLS}}=0.2$ and $\lambda_{\mathrm{Patch}}=0.8$, enabling effective transfer of both global and local knowledge while placing greater emphasis on patch-level representations for anomaly detection.

\section{Qualitative Results}
\label{app:E}

\begin{figure*}[t]
  \centering
   \includegraphics[width=\linewidth]{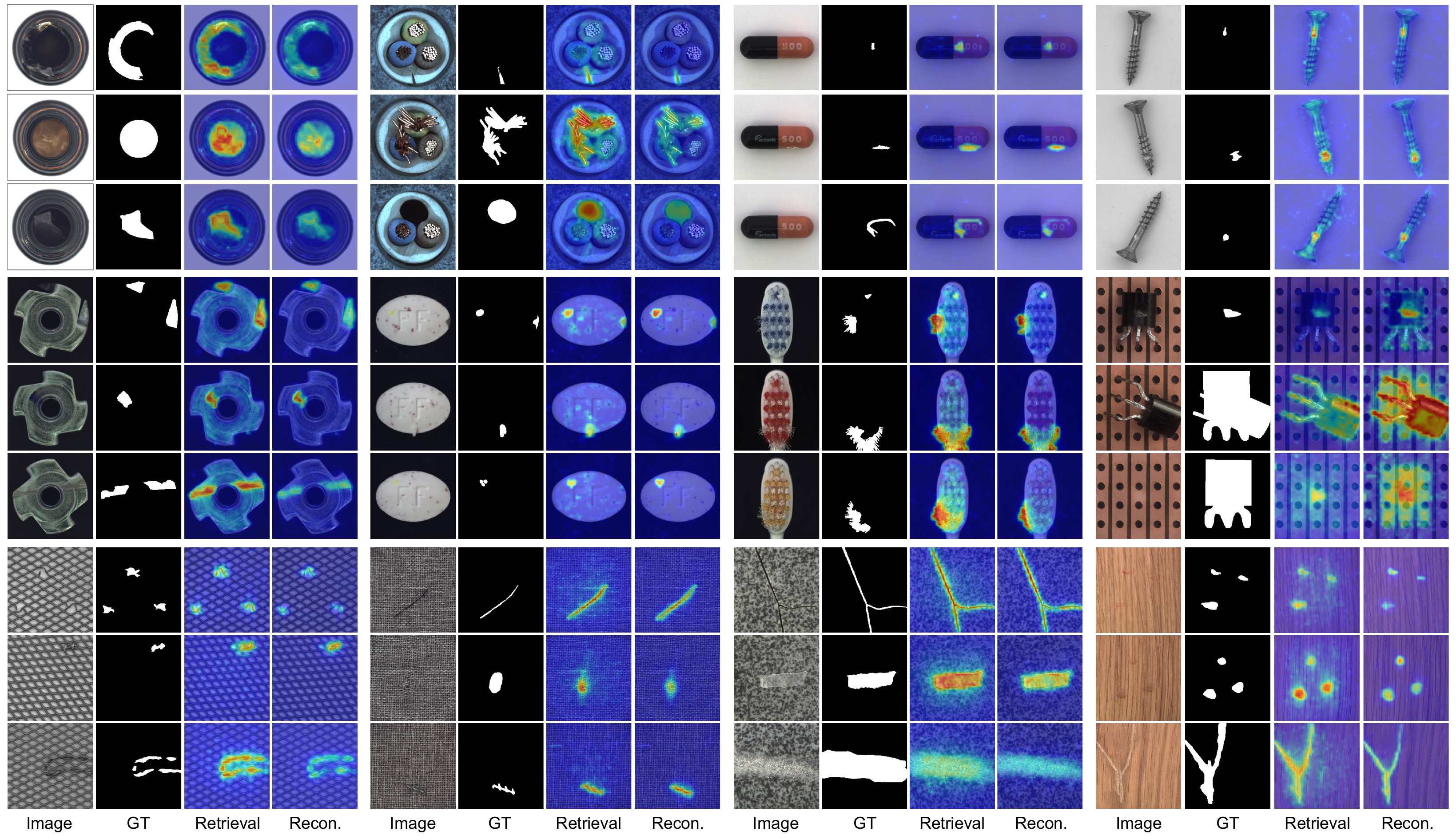}
   \caption{Qualitative results of ADiT-based methods on the MVTec-AD dataset under the multi-class setting.}
   \label{fig:figs2}
\end{figure*}

\begin{figure*}[t]
  \centering
   \includegraphics[width=\linewidth]{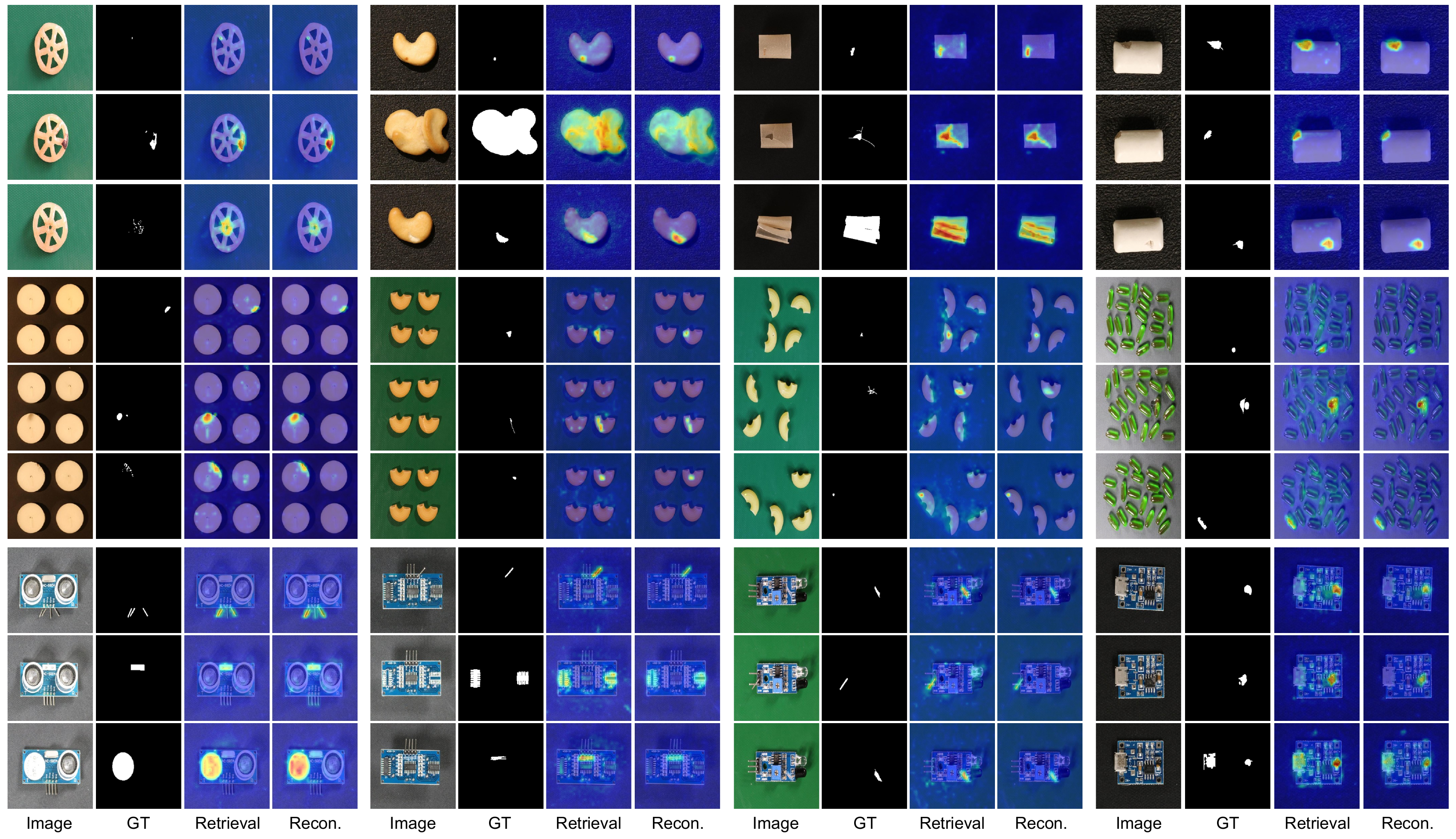}
   \caption{Qualitative results of ADiT-based methods on the VisA dataset under the multi-class setting.}
   \label{fig:figs3}
\end{figure*}

\begin{figure*}[t]
  \centering
   \includegraphics[width=\linewidth]{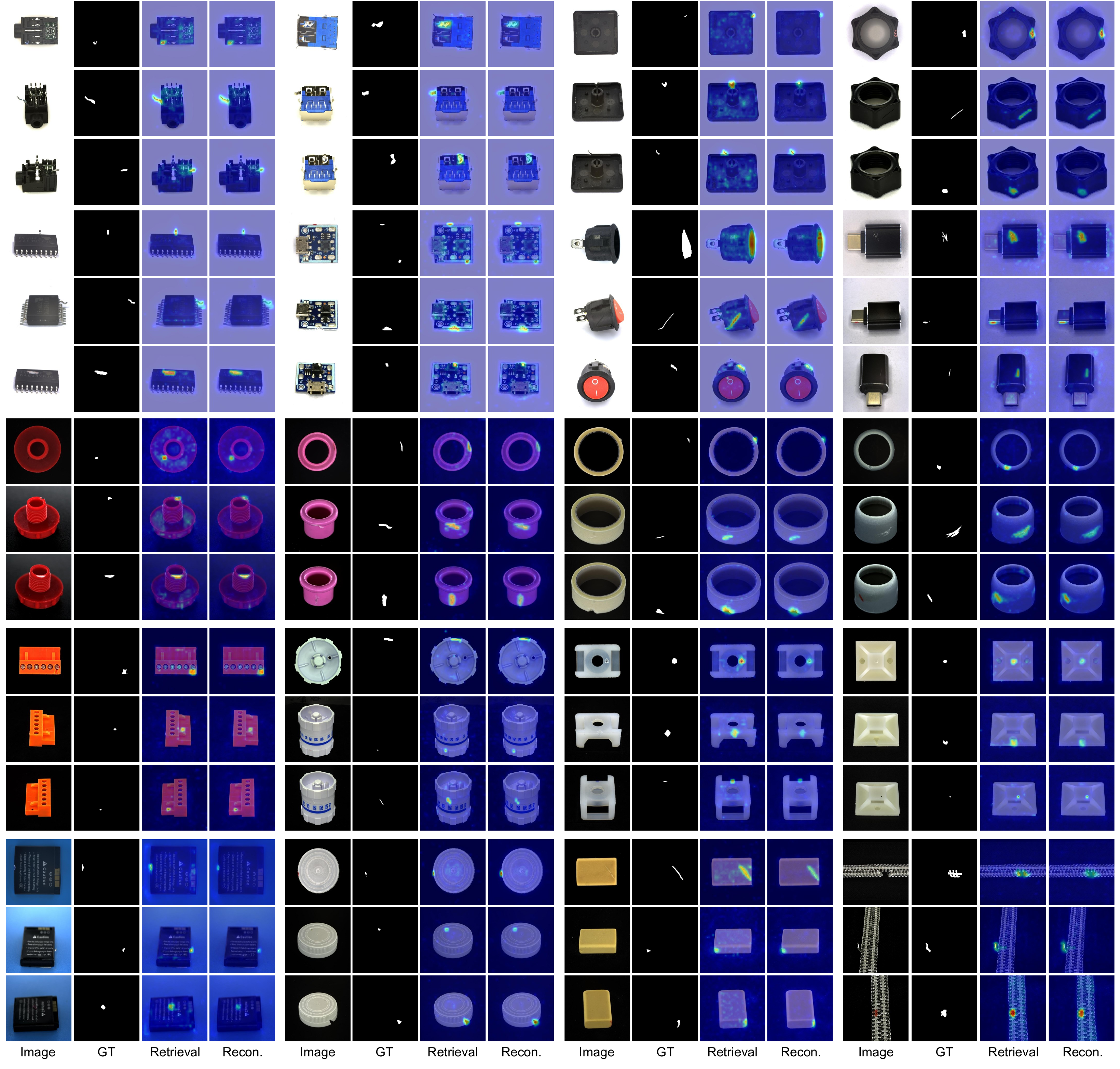}
   \caption{Qualitative results of ADiT-based methods on the Real-IAD dataset under the multi-class setting.}
   \label{fig:figs4}
\end{figure*}

\begin{figure*}[t]
  \centering
   \includegraphics[width=\linewidth]{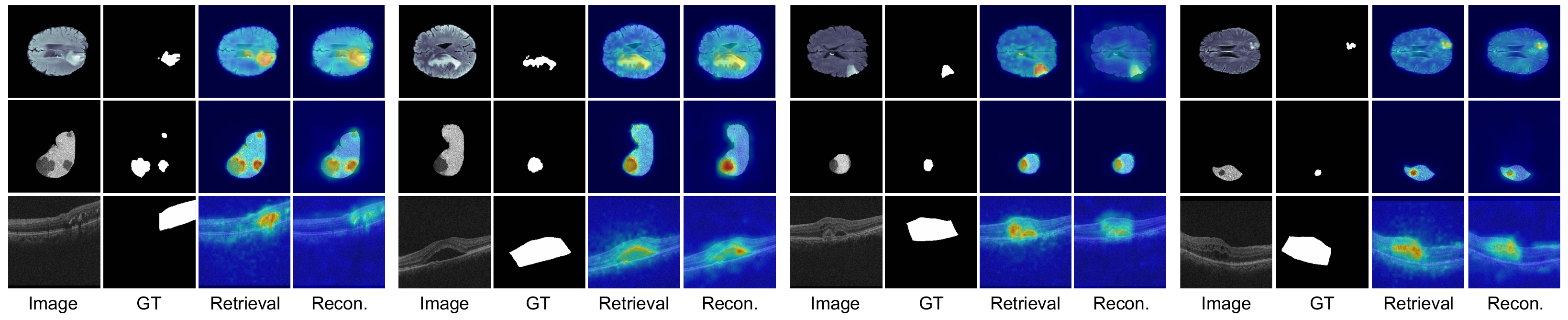}
   \caption{Qualitative results of ADiT-based methods on medical anomaly detection datasets.}
   \label{fig:figs5}
\end{figure*}

Figures~\ref{fig:figs2}--\ref{fig:figs5} respectively present the qualitative results of ADiT-based methods on MVTec-AD, VisA, Real-IAD, and medical anomaly detection datasets, using ADiT-Base as the backbone. The results consistently demonstrate the strong anomaly-discriminative capability of ADiT, further highlighting its robustness and broad applicability across diverse anomaly detection scenarios.

\section{Metrics for Each Category}
\label{app:F}

Tables~\ref{tab:metrics1}--\ref{tab:metrics7} present the category-specific anomaly detection metrics of ADiT-based methods under the multi-class, single-class, and few-shot settings. ADiT achieves satisfactory performance across most categories, demonstrating its broad applicability.

\clearpage

\clearpage

\clearpage

\begin{table*}[h]
  \centering
   \renewcommand\arraystretch{1.0}
     \resizebox{\linewidth}{!}{
    \begin{tabular}{c|ccc|ccc}
    \toprule
    \multirow{2}[2]{*}{Category} & \multicolumn{3}{c|}{Retrieval} & \multicolumn{3}{c}{Reconstruction} \\
\cmidrule{2-7}    \multicolumn{1}{c|}{} & ADiT-Small & ADiT-Base & ADiT-Large & ADiT-Small & ADiT-Base & ADiT-Large \\
    \midrule
    Bottle & \textbf{100.0}/99.15/89.21/\underline{97.82} & \textbf{100.0}/\underline{99.20}/\textbf{89.95}/\textbf{97.92} & \textbf{100.0}/99.15/\underline{89.59}/97.80 & \textbf{100.0}/98.88/81.28/96.14 & \textbf{100.0}/99.13/85.66/97.12 & \textbf{100.0}/\textbf{99.26}/87.13/97.28 \\
    Cable & 99.79/98.17/67.99/93.36 & \textbf{100.0}/98.08/60.91/93.01 & \underline{99.96}/97.78/56.56/92.71 & 99.42/98.02/60.50/92.08 & 99.91/\underline{98.74}/\underline{72.76}/\textbf{94.01} & \textbf{100.0}/\textbf{98.76}/\textbf{73.78}/\underline{93.80} \\
    Capsule & 98.60/99.46/70.14/98.66 & \textbf{99.28}/\textbf{99.53}/\underline{72.98}/\textbf{98.86} & 98.80/\underline{99.52}/\textbf{73.15}/\underline{98.80} & 98.84/99.21/61.21/98.44 & \underline{99.16}/99.43/66.37/98.54 & 99.12/99.45/69.83/98.64 \\
    Carpet & \textbf{100.0}/\textbf{99.58}/\textbf{84.63}/\underline{98.53} & \textbf{100.0}/99.37/\underline{83.69}/97.99 & \textbf{100.0}/99.51/83.37/\textbf{98.56} & \textbf{100.0}/\underline{99.56}/81.89/98.48 & \underline{99.92}/99.37/80.23/97.89 & \textbf{100.0}/99.38/77.67/97.77 \\
    Grid  & 97.49/98.65/49.29/94.84 & 99.42/99.04/\underline{54.49}/\textbf{96.31} & 99.50/\textbf{99.09}/\textbf{54.94}/\underline{96.24} & 99.42/98.81/49.18/95.06 & \underline{99.58}/\underline{99.05}/52.04/95.96 & \textbf{99.75}/98.99/50.77/95.52 \\
    Hazelnut & 99.54/99.46/\underline{84.41}/96.08 & \underline{99.68}/99.40/83.29/96.05 & 99.64/\textbf{99.53}/\textbf{87.31}/96.24 & \textbf{100.0}/98.85/69.75/96.33 & \textbf{100.0}/99.29/76.23/\underline{96.62} & \textbf{100.0}/\underline{99.47}/81.76/\textbf{96.69} \\
    Leather & \textbf{100.0}/99.63/65.38/99.02 & \textbf{100.0}/\textbf{99.72}/\underline{70.34}/\underline{99.13} & \textbf{100.0}/\underline{99.70}/\textbf{72.16}/\textbf{99.40} & \textbf{100.0}/99.55/60.28/99.05 & \textbf{100.0}/99.64/62.99/99.01 & \textbf{100.0}/99.49/53.67/98.79 \\
    Metal Nut & \textbf{100.0}/97.72/87.97/\underline{96.49} & \textbf{100.0}/97.59/87.13/\textbf{96.59} & \textbf{100.0}/97.48/86.56/96.47 & \textbf{100.0}/98.81/87.79/95.50 & \textbf{100.0}/\underline{99.20}/\underline{92.06}/96.19 & \textbf{100.0}/\textbf{99.24}/\textbf{92.13}/96.42 \\
    Pill  & 98.47/\textbf{99.58}/\textbf{90.95}/98.36 & 97.93/99.27/87.20/\textbf{98.49} & 98.69/99.43/\underline{90.49}/98.45 & \textbf{100.0}/98.84/74.47/98.41 & 99.40/99.18/77.56/98.12 & \underline{99.62}/\underline{99.51}/84.59/\underline{98.46} \\
    Screw & 92.11/98.81/48.17/95.28 & 93.35/98.66/54.55/94.80 & \underline{93.58}/\underline{99.01}/\textbf{60.56}/\underline{96.07} & 90.69/98.90/45.33/95.01 & 92.19/98.89/39.86/95.26 & \textbf{96.21}/\textbf{99.38}/\underline{57.05}/\textbf{97.00} \\
    Tile  & \textbf{100.0}/97.68/\underline{82.26}/94.03 & 99.89/97.99/81.31/94.66 & \underline{99.93}/\underline{98.11}/81.99/\underline{95.13} & \textbf{100.0}/97.67/\textbf{82.35}/94.39 & \textbf{100.0}/\textbf{98.12}/82.01/\textbf{95.15} & \textbf{100.0}/97.72/81.07/94.11 \\
    Toothbrush & \textbf{100.0}/99.45/70.77/96.57 & \textbf{100.0}/\underline{99.48}/\underline{72.38}/\underline{96.81} & \textbf{100.0}/\textbf{99.55}/\textbf{74.32}/\textbf{97.20} & \textbf{100.0}/98.77/51.78/93.13 & \underline{99.44}/99.22/58.49/94.94 & \textbf{100.0}/99.20/57.40/94.85 \\
    Transistor & 98.33/\underline{96.12}/70.75/\underline{93.80} & 98.42/95.83/\underline{71.41}/93.77 & \textbf{99.21}/\textbf{96.31}/\textbf{72.92}/\textbf{94.95} & 97.33/93.22/55.95/81.62 & \underline{99.04}/95.33/64.81/89.06 & 98.33/94.37/61.53/85.38 \\
    Wood  & 99.47/95.78/76.58/94.62 & 99.56/96.55/\textbf{79.95}/95.39 & 99.74/96.09/77.98/95.32 & \textbf{100.0}/\underline{97.53}/75.61/\underline{96.25} & \underline{99.91}/\textbf{98.02}/\underline{79.56}/\textbf{96.59} & 99.65/96.77/75.05/96.06 \\
    Zipper & 99.66/98.24/\underline{72.95}/95.22 & 99.71/97.44/68.79/93.19 & \textbf{99.95}/98.35/\textbf{74.59}/\underline{95.54} & 99.71/\underline{98.71}/66.39/95.51 & \underline{99.74}/98.49/63.24/94.91 & \textbf{99.95}/\textbf{98.94}/67.53/\textbf{96.46} \\
    \midrule
    \cellcolor{gray!15}\textbf{AVG}   & \cellcolor{gray!15}98.90/98.50/74.10/96.18 & \cellcolor{gray!15}99.15/98.48/\underline{74.56}/\underline{96.20} & \cellcolor{gray!15}\underline{99.27}/98.57/\textbf{75.77}/\textbf{96.59} & \cellcolor{gray!15}99.03/98.36/66.92/95.03 & \cellcolor{gray!15}99.22/\textbf{98.74}/70.26/95.96 & \cellcolor{gray!15}\textbf{99.51}/\underline{98.66}/71.40/95.81 \\
    \bottomrule
    \end{tabular}%
    }
    \vspace{-0.1cm}
    \caption{Anomaly detection performance of ADiT-based methods on the MVTec-AD dataset under the multi-class setting, employing I-AUC (\%), P-AUC (\%), P-AP (\%), and PRO (\%) as metrics.}
  \label{tab:metrics1}%
\end{table*}%

\begin{table*}[h]
    \centering
   \renewcommand\arraystretch{1.0}
     \resizebox{\linewidth}{!}{
    \begin{tabular}{c|ccc|ccc}
    \toprule
    \multirow{2}[2]{*}{Category} & \multicolumn{3}{c|}{Retrieval} & \multicolumn{3}{c}{Reconstruction} \\
\cmidrule{2-7}    \multicolumn{1}{c|}{} & ADiT-Small & ADiT-Base & ADiT-Large & ADiT-Small & ADiT-Base & ADiT-Large \\
    \midrule
    Candle & 96.64/99.21/49.18/94.99 & 96.52/99.32/\underline{51.40}/95.08 & 97.30/99.35/\textbf{53.39}/94.25 & 97.08/99.36/43.20/94.92 & \underline{97.81}/\textbf{99.59}/47.38/\textbf{96.38} & \textbf{98.59}/\underline{99.58}/45.90/\underline{96.32} \\
    Capsules & 90.70/99.65/72.30/95.27 & 93.23/\textbf{99.88}/\textbf{83.13}/\textbf{97.32} & 93.60/99.83/76.95/96.91 & 95.52/99.75/73.27/95.53 & \underline{96.15}/\underline{99.86}/\underline{77.24}/97.15 & \textbf{97.33}/99.84/75.87/\underline{97.22} \\
    Cashew & 97.74/99.37/72.74/97.32 & 96.10/\underline{99.42}/\textbf{77.64}/97.54 & \underline{98.48}/99.38/\underline{77.50}/96.65 & 98.32/98.76/55.10/\underline{97.74} & 98.40/99.18/61.42/\textbf{97.85} & \textbf{99.42}/\textbf{99.63}/74.84/97.59 \\
    Chewinggum & 98.30/99.40/77.67/91.11 & 98.54/99.33/\underline{83.60}/90.44 & 98.64/99.26/\textbf{84.29}/89.66 & 98.44/99.52/65.52/93.43 & \underline{99.12}/\textbf{99.67}/82.79/\textbf{95.11} & \textbf{99.46}/\underline{99.64}/78.90/\underline{94.31} \\
    Fryum & 97.28/96.02/40.04/\underline{94.01} & 96.90/95.72/38.92/93.90 & 97.50/95.99/41.78/\textbf{94.26} & \textbf{98.42}/96.28/40.85/93.54 & 96.78/\textbf{96.95}/\textbf{44.61}/93.64 & \underline{97.64}/\underline{96.78}/\underline{44.37}/93.83 \\
    Macaroni1 & 94.68/99.68/37.04/97.84 & 96.63/99.68/\underline{40.89}/97.88 & 98.05/99.73/\textbf{46.68}/97.66 & 94.20/99.67/35.93/97.84 & \textbf{98.42}/\underline{99.76}/38.03/\textbf{98.32} & \underline{98.22}/\textbf{99.79}/38.91/\underline{98.00} \\
    Macaroni2 & 85.59/99.21/29.09/96.43 & 84.57/99.12/\underline{30.49}/96.16 & 88.96/99.28/\textbf{34.72}/96.89 & 89.55/99.34/22.64/96.92 & \textbf{91.65}/\underline{99.49}/27.72/\underline{97.03} & \underline{91.22}/\textbf{99.52}/28.02/\textbf{97.32} \\
    PCB1  & 98.23/\textbf{99.74}/82.22/\textbf{96.02} & 96.76/\underline{99.63}/78.11/94.89 & 97.70/\textbf{99.74}/\underline{87.15}/\underline{95.33} & 97.83/99.32/83.56/93.89 & \underline{98.34}/99.42/85.41/94.30 & \textbf{98.88}/99.51/\textbf{87.51}/94.74 \\
    PCB2  & 96.02/\underline{98.82}/28.93/90.92 & 94.75/98.80/27.08/\underline{91.13} & 96.23/\textbf{99.05}/32.16/\textbf{92.17} & \underline{96.64}/97.61/\underline{46.67}/86.15 & 96.50/98.30/42.63/90.70 & \textbf{97.26}/98.23/\textbf{48.11}/90.91 \\
    PCB3  & 96.04/\underline{98.83}/36.38/\textbf{93.27} & 97.13/\textbf{98.86}/33.32/91.37 & \textbf{98.59}/\textbf{98.86}/37.63/\underline{93.05} & 94.48/97.12/\textbf{42.30}/88.55 & 96.33/98.17/\underline{38.42}/89.86 & \underline{97.47}/98.48/36.93/92.44 \\
    PCB4  & 99.02/99.09/54.69/95.36 & \underline{99.14}/99.15/54.57/95.35 & 98.97/\underline{99.32}/\underline{58.72}/\textbf{96.28} & 98.94/98.71/49.95/93.54 & 98.97/98.79/50.12/93.52 & \textbf{99.23}/\textbf{99.33}/\textbf{59.26}/\underline{95.71} \\
    Pipe Fryum & 99.16/\textbf{99.66}/\textbf{75.48}/\textbf{97.98} & 97.54/99.57/73.04/\textbf{97.98} & 99.14/99.58/\underline{73.96}/\underline{97.92} & \textbf{99.56}/99.35/59.42/97.31 & 98.06/99.56/68.66/97.20 & \underline{99.22}/\underline{99.60}/70.82/96.86 \\
    \midrule
    \cellcolor{gray!15}\textbf{AVG}   & \cellcolor{gray!15}95.78/99.06/54.65/95.04 & \cellcolor{gray!15}95.65/99.04/56.02/94.92 & \cellcolor{gray!15}96.93/\underline{99.12}/\textbf{58.75}/\underline{95.09} & \cellcolor{gray!15}96.58/98.73/51.53/94.11 & \cellcolor{gray!15}\underline{97.21}/99.06/55.37/\underline{95.09} & \cellcolor{gray!15}\textbf{97.83}/\textbf{99.16}/\underline{57.45}/\textbf{95.44} \\
    \bottomrule
    \end{tabular}%
    }
    \vspace{-0.1cm}
    \caption{Anomaly detection performance of ADiT-based methods on the VisA dataset under the multi-class setting, employing I-AUC (\%), P-AUC (\%), P-AP (\%), and PRO (\%) as metrics.}
  \label{tab:metrics2}%
\end{table*}%

\begin{table*}[h]
\centering
   \renewcommand\arraystretch{1.}
   \resizebox{\linewidth}{!}{
    \begin{tabular}{c|ccc|ccc}
    \toprule
    \multirow{2}[2]{*}{Category} & \multicolumn{3}{c|}{Retrieval} & \multicolumn{3}{c}{Reconstruction} \\
\cmidrule{2-7}    \multicolumn{1}{c|}{} & ADiT-Small & ADiT-Base & ADiT-Large & ADiT-Small & ADiT-Base & ADiT-Large \\
    \midrule
    Audio Jack & \underline{86.00}/98.81/50.54/91.29 & 85.06/\underline{98.92}/\textbf{52.14}/\underline{92.15} & \textbf{86.08}/\textbf{98.94}/\underline{52.08}/\textbf{92.26} & 80.74/97.80/25.10/87.02 & 82.09/98.32/37.48/89.29 & 83.16/98.36/41.81/89.01 \\
    Bottle Cap & \textbf{88.01}/\textbf{99.78}/42.86/\textbf{98.56} & 86.96/99.76/\underline{47.80}/98.40 & \underline{87.97}/\underline{99.77}/\textbf{48.82}/\underline{98.52} & 84.64/99.48/35.81/97.40 & 84.44/99.46/34.47/97.47 & 84.71/99.47/32.33/96.89 \\
    Button Battery & 83.93/99.55/71.16/95.36 & 84.60/\underline{99.56}/\underline{72.58}/\textbf{95.58} & 84.16/\textbf{99.57}/\textbf{72.60}/\underline{95.49} & \textbf{85.89}/99.03/31.69/90.57 & 84.70/99.19/34.09/92.47 & \underline{85.28}/99.39/37.24/93.73 \\
    End Cap & 83.65/99.02/29.62/95.90 & \textbf{86.50}/\underline{99.08}/\textbf{37.62}/\textbf{96.20} & \underline{84.98}/\textbf{99.13}/\underline{31.81}/\underline{96.16} & 80.84/97.89/22.71/93.27 & 82.55/98.38/25.08/94.97 & 82.54/98.65/26.20/94.91 \\
    Eraser & \textbf{93.18}/99.75/50.35/98.14 & 92.30/99.72/52.81/97.74 & \underline{92.77}/99.76/\textbf{55.11}/98.07 & 92.68/99.75/51.06/\underline{98.27} & 92.62/\underline{99.78}/48.93/98.02 & 92.30/\textbf{99.81}/\underline{53.64}/\textbf{98.57} \\
    Fire Hood & 86.61/99.44/32.59/96.11 & \underline{86.67}/99.49/35.95/\underline{96.33} & \textbf{87.96}/\textbf{99.52}/39.67/\textbf{96.46} & 83.44/99.17/37.17/94.18 & 84.66/99.40/\underline{42.23}/95.77 & 84.97/\underline{99.51}/\textbf{42.29}/95.96 \\
    Mint  & 77.77/98.40/29.04/90.13 & 79.40/98.69/\underline{30.54}/\underline{90.25} & \underline{80.10}/98.60/\textbf{32.25}/\textbf{90.27} & 76.46/98.31/24.01/86.16 & 79.83/\textbf{98.78}/25.38/87.84 & \textbf{81.16}/\underline{98.76}/28.13/87.51 \\
    Mounts &87.08/99.49/43.29/98.02 & 87.06/\textbf{99.54}/\textbf{47.02}/98.09 & 87.02/99.50/45.02/98.05 & \underline{89.00}/\textbf{99.54}/40.29/98.29 & 88.42/\underline{99.52}/41.77/\underline{98.50} & \textbf{89.42}/\underline{99.52}/\underline{45.27}/\textbf{98.60} \\
    PCB   & 89.16/99.42/57.91/95.87 & \underline{89.61}/\underline{99.53}/\underline{60.38}/\underline{96.52} & \textbf{89.90}/\textbf{99.57}/\textbf{61.33}/\textbf{96.64} & 78.86/95.68/18.08/84.15 & 81.92/97.63/29.50/88.46 & 82.43/98.42/38.11/91.38 \\
    Phone Battery & \textbf{93.13}/98.98/43.26/\underline{98.06} & \underline{92.87}/98.79/44.89/98.05 & 92.85/\underline{99.63}/50.80/\textbf{98.08} & 88.83/99.44/62.52/95.90 & 89.74/99.61/\underline{66.54}/97.16 & 90.21/\textbf{99.68}/\textbf{67.42}/96.95 \\
    Plastic Nut & 90.20/\underline{99.71}/52.04/98.27 & \underline{90.36}/\underline{99.71}/\underline{54.32}/\underline{98.31} & \textbf{90.91}/\textbf{99.74}/\textbf{55.70}/\textbf{98.32} & 82.26/99.22/36.19/96.04 & 86.45/99.59/39.61/97.32 & 85.93/99.55/39.20/96.99 \\
    Plastic Plug & 89.28/\underline{99.52}/37.16/97.01 & \underline{89.36}/\underline{99.52}/\underline{41.68}/97.01 & \textbf{90.70}/\textbf{99.60}/\textbf{44.91}/\textbf{97.60} & 86.66/99.33/32.91/96.62 & 86.89/99.37/34.36/96.68 & 87.53/99.51/36.49/\underline{97.39} \\
    Porcelain Doll & 91.30/99.65/44.48/98.17 & 90.90/99.64/46.72/98.06 & 91.01/99.63/\textbf{48.34}/98.04 & 91.04/99.68/40.29/\underline{98.35} & \underline{91.74}/\underline{99.69}/40.96/98.32 & \textbf{91.77}/\textbf{99.71}/\underline{46.92}/\textbf{98.42}\\
    Regulator & \underline{82.77}/\underline{99.48}/42.59/\underline{96.68} & 82.33/99.45/\underline{50.01}/96.39 & \textbf{83.88}/\textbf{99.57}/\textbf{50.82}/\textbf{97.29} & 76.59/98.80/24.97/93.00 & 73.41/98.95/33.08/93.72 & 77.64/99.13/42.65/94.56 \\
    Rolled Strip Base & \underline{98.44}/\underline{99.92}/61.24/99.67 & 98.36/\textbf{99.93}/\textbf{67.76}/\underline{99.70} & \textbf{98.55}/\textbf{99.93}/\underline{66.49}/\textbf{99.71} & 96.13/99.81/41.87/99.17 & 96.81/99.86/49.12/99.25 & 96.81/99.87/51.87/99.27 \\
    Sim Card Set & \underline{96.86}/\underline{99.50}/66.58/\underline{96.07} & \textbf{97.06}/\textbf{99.61}/\textbf{69.71}/\textbf{96.69} & 96.76/99.49/\underline{67.58}/95.92 & 95.50/99.29/59.21/94.64 & 95.66/99.45/61.34/95.38 & 95.12/99.46/62.34/95.51\\
    Switch & 93.41/96.89/58.08/93.59 & \textbf{94.38}/\underline{97.18}/\underline{61.66}/\underline{94.07} & \underline{94.03}/\textbf{97.22}/\textbf{62.16}/\textbf{94.21} & 85.26/91.83/22.60/87.35 & 86.32/94.48/38.09/90.70 & 89.52/94.87/46.13/91.69 \\
    Tape  & 97.28/99.78/61.17/99.06 & 97.65/99.79/\underline{66.71}/99.18 & \textbf{98.05}/\underline{99.82}/\textbf{67.44}/\textbf{99.28} & 96.00/99.74/49.17/98.74 & 96.38/99.78/50.37/99.00 & \underline{97.90}/\textbf{99.84}/55.85/\underline{99.26} \\
    Terminal Block & 92.73/99.81/54.14/99.17 & \underline{93.38}/\textbf{99.84}/\underline{57.91}/\underline{99.20} & \textbf{93.86}/\underline{99.83}/\textbf{58.51}/\textbf{99.27} & 83.67/98.99/46.69/97.77 & 87.92/99.21/51.27/98.34 & 87.17/99.21/49.46/98.14\\
    Toothbrush & 89.94/\textbf{98.33}/38.52/\textbf{94.31} & 90.35/98.08/38.59/93.76 & \underline{91.14}/\underline{98.27}/\textbf{42.42}/\underline{94.18} & 90.75/97.28/34.20/92.05 & 90.83/97.64/37.61/92.15 & \textbf{91.83}/98.10/\underline{41.65}/94.14\\
    Toy   & \underline{84.76}/92.75/\underline{27.82}/\underline{89.26} & 83.45/92.64/27.49/89.11 & \textbf{84.79}/92.33/\textbf{29.02}/\textbf{89.35} & 78.25/\underline{93.24}/19.23/86.10 & 79.96/93.02/20.90/86.74 & 83.42/\textbf{94.25}/21.46/88.82\\
    Toy Brick & 78.25/98.60/40.58/92.73 & 78.39/98.57/42.91/92.42 & 78.65/98.55/43.39/93.22 & \textbf{85.89}/99.15/43.12/93.57 & \underline{84.23}/\underline{99.26}/\underline{46.20}/\underline{93.93} & 84.04/\textbf{99.29}/\textbf{47.62}/\textbf{94.50} \\
    Transistor1 & \textbf{94.98}/99.17/54.26/96.15 & \underline{94.94}/\textbf{99.22}/\underline{55.81}/\textbf{96.42} & 94.06/\underline{99.19}/\textbf{56.93}/\underline{96.25} & 85.11/98.48/43.62/93.49 & 90.67/98.90/49.80/94.71 & 91.00/98.82/50.82/94.86 \\
    U-block & 91.79/\underline{99.78}/56.57/98.05 & \underline{91.81}/\underline{99.78}/\underline{61.11}/97.92 & \textbf{92.42}/\textbf{99.79}/\textbf{65.01}/\underline{98.14} & 89.41/99.63/45.64/97.87 & 88.69/99.61/43.91/97.91 & 88.89/99.74/50.09/\textbf{98.25} \\
    USB   & 92.07/99.13/44.62/96.59 & \underline{92.75}/\underline{99.22}/\underline{47.57}/\underline{96.88} & \textbf{93.25}/\textbf{99.29}/\textbf{49.46}/\textbf{97.20} & 77.05/96.76/23.46/87.69 & 85.12/97.77/36.05/91.73 & 88.71/98.21/39.42/92.99 \\
    USB Adaptor & 85.12/99.23/33.07/93.20 & \underline{85.95}/\underline{99.24}/\textbf{40.68}/93.32 & 85.58/99.15/\underline{40.59}/92.80 & \textbf{90.75}/98.95/26.90/92.11 & 81.79/99.17/25.83/\textbf{94.48} & 81.39/\textbf{99.28}/31.10/\underline{94.11} \\
    VC Pill & 91.06/98.82/68.66/93.01 & 90.55/98.87/\underline{70.14}/93.01 & 90.96/98.69/70.10/91.87 & \underline{91.19}/99.09/59.32/94.85 & 91.01/\textbf{99.32}/65.27/\underline{95.54} & \textbf{91.40}/\underline{99.30}/\textbf{70.44}/\textbf{95.63} \\
    Wooden Beads & 88.79/99.28/57.33/94.75 & 88.67/99.17/\underline{59.66}/93.97 & \textbf{89.97}/99.30/\textbf{64.34}/94.90 & 87.06/99.30/47.25/95.36 & 87.39/\underline{99.42}/47.74/\underline{96.22} & \underline{89.41}/\textbf{99.56}/52.72/\textbf{96.75} \\
    Wood Stick & 85.42/99.20/\textbf{60.46}/93.95 & 85.52/\textbf{99.29}/55.38/94.44 & 85.44/\underline{99.28}/\underline{60.01}/94.29 & \textbf{87.84}/98.96/57.83/93.98 & \underline{87.70}/99.19/54.14/\textbf{95.24} & 87.44/\textbf{99.29}/59.92/\underline{95.09} \\
    Zipper & 98.82/99.02/53.95/97.67 & \textbf{98.99}/\underline{99.06}/\underline{55.94}/\underline{97.76} & \underline{98.95}/\textbf{99.11}/\textbf{57.27}/\textbf{97.81} & 95.30/98.08/37.51/94.72 & 98.13/98.62/45.91/96.19 & 98.47/98.60/45.88/96.08 \\
    \midrule
    \cellcolor{gray!15}\textbf{AVG} & \cellcolor{gray!15}89.39/99.01/48.80/95.83 & \cellcolor{gray!15}\underline{89.54}/\underline{99.03}/\underline{51.78}/\underline{95.90} & \cellcolor{gray!15}\textbf{89.89}/\textbf{99.06}/\textbf{53.00}/\textbf{95.99} & \cellcolor{gray!15}86.44/98.39/38.01/93.62 & \cellcolor{gray!15}87.27/98.75/41.90/94.78 & \cellcolor{gray!15}88.05/98.91/45.15/95.20 \\
    \bottomrule
    \end{tabular}%
    }
    \vspace{-0.1cm}
   \caption{Anomaly detection performance of ADiT-based methods on the Real-IAD dataset under the multi-class setting, employing I-AUC (\%), P-AUC (\%), P-AP (\%), and PRO (\%) as metrics.}
  \label{tab:metrics3}%
\end{table*}%

\clearpage

\begin{table*}[h]
 \centering
   \renewcommand\arraystretch{1.}
     \resizebox{\linewidth}{!}{
    \begin{tabular}{c|ccc|ccc}
    \toprule
    \multirow{2}[2]{*}{Category} & \multicolumn{3}{c|}{Retrieval} & \multicolumn{3}{c}{Reconstruction} \\
\cmidrule{2-7}    \multicolumn{1}{c|}{} & ADiT-Small & ADiT-Base & ADiT-Large & ADiT-Small & ADiT-Base & ADiT-Large \\
    \midrule
    Bottle & \textbf{100.0}/99.15/89.21/\underline{97.82} & \textbf{100.0}/99.20/\textbf{89.95}/\textbf{97.92} & \textbf{100.0}/99.15/\underline{89.59}/97.80 & \textbf{100.0}/\underline{99.21}/85.41/97.17 & \textbf{100.0}/\textbf{99.29}/87.64/97.50 & \textbf{100.0}/\textbf{99.29}/87.65/97.51 \\
     Cable & 99.79/98.78/\textbf{82.48}/94.56 & \textbf{100.0}/98.70/81.13/94.33 & \underline{99.96}/98.72/\underline{82.12}/94.21 & \underline{99.96}/98.63/76.64/93.90 & \textbf{100.0}/\textbf{99.04}/79.74/\textbf{94.96} & \textbf{100.0}/\underline{98.94}/79.82/\underline{94.69} \\
    Capsule & 98.60/99.46/70.14/98.66 & 99.28/\textbf{99.53}/\underline{72.98}/\textbf{98.86} & 98.80/\underline{99.52}/\textbf{73.13}/98.79 & \underline{99.64}/99.42/66.36/98.70 & 99.56/99.51/68.74/\underline{98.80} & \textbf{99.68}/99.44/71.97/98.72 \\
    Carpet & \textbf{100.0}/\textbf{99.58}/\textbf{84.63}/\underline{98.53} & \textbf{100.0}/99.37/\underline{83.69}/97.98 & \textbf{100.0}/\underline{99.51}/83.37/\textbf{98.56} & \textbf{100.0}/\underline{99.51}/79.79/98.29 & \underline{99.96}/99.35/80.03/97.88 & \textbf{100.0}/99.43/75.15/98.11 \\
    Grid  & 97.49/98.65/49.29/94.84 & 99.42/99.04/\underline{54.49}/96.31 & 99.50/99.09/\textbf{54.95}/96.23 & \underline{99.67}/99.07/50.27/96.12 & \textbf{99.92}/\textbf{99.26}/53.72/\textbf{96.77} & \textbf{99.92}/\underline{99.21}/53.07/\underline{96.64} \\
    Hazelnut & 99.54/\underline{99.46}/\underline{84.41}/96.08 & \underline{99.68}/99.40/83.27/96.05 & 99.64/\textbf{99.53}/\textbf{87.40}/96.23 & \textbf{100.0}/99.11/72.27/96.37 & \textbf{100.0}/\underline{99.46}/79.67/\textbf{96.98} & \textbf{100.0}/\textbf{99.53}/83.09/\underline{96.85} \\
    Leather & \textbf{100.0}/99.63/65.38/99.02 & \textbf{100.0}/\textbf{99.72}/\underline{70.33}/99.13 & \textbf{100.0}/99.70/\textbf{72.16}/\textbf{99.40} & \textbf{100.0}/99.60/65.97/99.25 & \textbf{100.0}/\underline{99.71}/69.59/\underline{99.30} & \textbf{100.0}/99.64/66.22/99.29 \\
    Metal Nut & \textbf{100.0}/97.72/\underline{87.97}/\underline{96.49} & \textbf{100.0}/97.59/87.14/\textbf{96.59} & \textbf{100.0}/97.48/86.57/96.47 & \textbf{100.0}/98.66/84.60/95.55 & \textbf{100.0}/\underline{98.89}/87.46/96.00 & \textbf{100.0}/\textbf{98.95}/\textbf{88.31}/96.16 \\
    Pill  & 98.47/\textbf{99.58}/\textbf{90.95}/98.36 & 97.95/99.27/87.20/\textbf{98.49} & 98.69/\underline{99.43}/\underline{90.55}/\underline{98.46} & \textbf{99.92}/98.94/78.91/98.17 & 99.78/98.91/76.97/97.50 & \underline{99.81}/99.26/82.97/98.41 \\
    Screw &92.11/98.81/48.17/95.28 & 93.36/98.66/54.55/94.80 & 93.58/99.01/\textbf{60.56}/96.07 & 94.57/99.26/52.31/96.73 & \underline{94.71}/\underline{99.35}/52.53/\underline{97.10} & \textbf{97.93}/\textbf{99.53}/\underline{59.55}/\textbf{97.73} \\
    Tile  & \textbf{100.0}/97.68/\textbf{82.25}/94.03 & 99.89/97.99/81.31/94.65 & \underline{99.93}/\textbf{98.11}/\underline{81.99}/\textbf{95.13} & \textbf{100.0}/97.86/77.56/94.41 & \textbf{100.0}/\underline{98.09}/77.21/\underline{94.88} & \textbf{100.0}/97.90/75.23/94.43 \\
    Toothbrush & \textbf{100.0}/99.43/69.49/96.54 & \textbf{100.0}/\underline{99.47}/\underline{71.40}/\underline{96.80} & \textbf{100.0}/\textbf{99.54}/\textbf{73.45}/\textbf{97.21} & \underline{99.17}/98.91/49.07/93.67 & 98.89/99.23/57.49/95.50 & \textbf{100.0}/99.26/57.18/95.80 \\
    Transistor & 98.33/96.12/70.75/\underline{93.80} & 98.42/95.83/71.41/93.77 & \textbf{99.21}/\underline{96.31}/\textbf{72.93}/\textbf{94.95} & 97.83/95.66/63.81/85.81 & \underline{99.04}/\textbf{96.69}/\underline{72.53}/91.45 & 98.17/95.52/65.68/88.68 \\
    Wood  & 99.47/95.78/76.58/94.62 & 99.56/96.55/\textbf{79.93}/95.37 & \underline{99.74}/96.09/77.98/95.31 & \textbf{100.0}/\underline{97.92}/75.75/\textbf{96.61} & \textbf{100.0}/\textbf{98.03}/\underline{79.57}/\underline{96.50} & \underline{99.74}/97.16/75.65/96.04 \\
    Zipper & 99.66/98.24/\underline{72.95}/95.22 & 99.71/97.44/68.79/93.17 & 99.95/98.35/\textbf{74.59}/95.50 & 99.87/98.93/66.01/96.40 & \textbf{100.0}/\underline{98.96}/64.60/\underline{96.43} & \underline{99.97}/\textbf{99.06}/67.35/\textbf{96.92} \\
    \midrule
    \cellcolor{gray!15}\textbf{AVG}   & \cellcolor{gray!15}98.90/98.54/74.98/96.26 & \cellcolor{gray!15}99.15/98.52/\underline{75.84}/96.28 & \cellcolor{gray!15}99.27/98.64/\textbf{77.42}/\textbf{96.69} & \cellcolor{gray!15}99.38/98.71/69.65/95.81 & \cellcolor{gray!15}\underline{99.46}/\textbf{98.92}/72.50/\underline{96.50} & \cellcolor{gray!15}\textbf{99.68}/\underline{98.81}/72.59/96.40 \\
    \bottomrule
    \end{tabular}%
    }
    \vspace{-0.1cm}
    \caption{Anomaly detection performance of ADiT-based methods on the MVTec-AD dataset under the single-class setting, employing I-AUC (\%), P-AUC (\%), P-AP (\%), and PRO (\%) as metrics.}
  \label{tab:metrics4}%
\end{table*}%

\begin{table*}[h]
 \centering
   \renewcommand\arraystretch{1.}
     \resizebox{\linewidth}{!}{
    \begin{tabular}{c|ccc|ccc}
    \toprule
    \multirow{2}[2]{*}{Category} & \multicolumn{3}{c|}{Retrieval} & \multicolumn{3}{c}{Reconstruction} \\
\cmidrule{2-7}    \multicolumn{1}{c|}{} & ADiT-Small & ADiT-Base & ADiT-Large & ADiT-Small & ADiT-Base & ADiT-Large \\
    \midrule
    Candle & 96.64/99.21/49.18/94.99 & 96.63/99.32/51.59/95.07 & 97.30/99.35/\textbf{53.47}/94.26 & 97.94/99.47/47.01/95.37 & \textbf{98.70}/\textbf{99.63}/49.62/\underline{96.45} & \underline{98.56}/\underline{99.58}/\underline{52.79}/\textbf{96.46} \\
    Capsules & 90.70/99.65/72.30/95.27 & 93.23/\textbf{99.88}/\textbf{83.14}/\textbf{97.30} & 93.60/99.83/76.94/96.91 & 95.00/99.81/75.74/96.50 & \underline{97.13}/\underline{99.86}/\underline{79.21}/\underline{97.07} & \textbf{97.95}/99.83/74.68/96.84 \\
    Cashew & 97.74/99.37/72.74/97.32 & 96.08/99.42/\textbf{77.64}/97.53 & 98.50/99.38/\underline{77.50}/96.67 & \underline{98.94}/99.54/68.07/\underline{97.78} & 98.66/\textbf{99.60}/69.54/\textbf{97.98} & \textbf{99.12}/\underline{99.58}/67.83/97.68 \\
    Chewinggum & 98.30/99.40/77.67/91.11 & 98.54/99.33/\underline{83.58}/90.43 & 98.62/99.26/\textbf{84.26}/89.63 & 99.36/\underline{99.58}/74.89/93.90 & \underline{99.56}/\textbf{99.65}/80.42/\textbf{94.70} & \textbf{99.76}/\textbf{99.65}/76.80/\underline{94.39} \\
    Fryum & 97.28/96.02/40.04/\underline{94.01} & 96.92/95.72/38.93/93.89 & 97.46/95.99/\underline{41.78}/\textbf{94.25} & \textbf{99.26}/96.27/39.11/93.01 & 98.16/\textbf{96.58}/39.60/93.55 & \underline{98.94}/\underline{96.31}/\textbf{45.19}/93.91 \\
    Macaroni1 & 94.68/99.68/37.04/97.84 & 96.64/99.68/40.87/97.86 & 98.05/99.73/\textbf{46.67}/97.65 & 98.56/\underline{99.81}/36.36/98.00 & \textbf{99.24}/\textbf{99.84}/39.66/\textbf{98.53} & \underline{99.19}/\textbf{99.84}/\underline{45.77}/\underline{98.04} \\
    Macaroni2 & 85.59/99.21/29.09/96.43 & 84.57/99.12/30.49/96.15 & 88.97/99.28/\underline{34.74}/96.90 & 94.49/\underline{99.61}/26.99/97.93 & \underline{95.53}/\textbf{99.70}/28.47/\textbf{98.07} & \textbf{96.12}/\textbf{99.70}/\textbf{38.63}/\underline{98.03} \\
    PCB1  & 98.23/\textbf{99.80}/89.83/\textbf{96.85} & 96.76/99.70/\underline{89.97}/95.58 & 97.70/\underline{99.77}/\textbf{90.82}/95.65 & 98.58/99.54/88.05/95.49 & \underline{98.74}/99.61/88.94/95.77 & \textbf{99.13}/99.69/81.41/\underline{96.46} \\
    PCB2  & 96.02/98.82/28.93/90.92 & 94.74/98.80/27.08/91.11 & 96.24/\textbf{99.05}/32.18/92.15 & \underline{97.94}/98.66/29.93/90.98 & 97.68/\underline{98.92}/\underline{38.51}/\underline{92.80} & \textbf{98.00}/98.90/\textbf{48.44}/\textbf{93.31} \\
    PCB3  & 96.04/98.83/36.38/\underline{93.27} & 97.11/\underline{98.86}/33.33/91.35 & \textbf{98.63}/\underline{98.86}/\underline{37.63}/93.05 & 96.62/98.73/33.92/92.09 & \underline{98.04}/\underline{98.86}/34.41/91.69 & \textbf{98.63}/\textbf{99.09}/\textbf{43.98}/\textbf{94.18} \\
    PCB4  & 99.02/99.09/54.69/95.36 & 99.14/99.15/54.57/95.35 & 98.97/\underline{99.32}/\underline{58.72}/\textbf{96.27} & 99.13/98.68/50.88/92.62 & \underline{99.24}/99.06/51.62/94.43 & \textbf{99.52}/\textbf{99.46}/\textbf{60.17}/\underline{96.24} \\
    Pipe Fryum & 99.16/\textbf{99.66}/\textbf{75.92}/\textbf{97.98} & 97.52/99.57/73.05/\textbf{97.98} & 99.14/\underline{99.58}/\underline{73.97}/\underline{97.91} & \textbf{99.82}/99.42/59.76/97.31 & \underline{99.70}/99.54/65.64/97.60 & \underline{99.70}/99.53/69.22/97.43 \\
    \midrule
    \cellcolor{gray!15}\textbf{AVG}   & \cellcolor{gray!15}95.78/99.06/55.32/95.11 & \cellcolor{gray!15}95.66/99.05/57.02/94.97 & \cellcolor{gray!15}96.93/99.12/\textbf{59.06}/95.11 & \cellcolor{gray!15}97.97/99.09/52.56/95.08 & \cellcolor{gray!15}\underline{98.37}/\underline{99.24}/55.47/\underline{95.72} & \cellcolor{gray!15}\textbf{98.72}/\textbf{99.26}/\underline{58.74}/\textbf{96.08} \\
    \bottomrule
    \end{tabular}%
    }
    \vspace{-0.1cm}
    \caption{Anomaly detection performance of ADiT-based methods on the VisA dataset under the single-class setting, employing I-AUC (\%), P-AUC (\%), P-AP (\%), and PRO (\%) as metrics.}
  \label{tab:metrics5}%
\end{table*}%

\begin{table*}[h]
\centering
   \renewcommand\arraystretch{1.}
   \resizebox{\linewidth}{!}{
    \begin{tabular}{c|ccc|ccc}
    \toprule
    \multirow{2}[2]{*}{Category} & \multicolumn{3}{c|}{Retrieval} & \multicolumn{3}{c}{Reconstruction} \\
\cmidrule{2-7}    \multicolumn{1}{c|}{} & ADiT-Small & ADiT-Base & ADiT-Large & ADiT-Small & ADiT-Base & ADiT-Large \\
    \midrule
    Audio Jack & 86.00/98.81/50.54/91.29 & 85.06/98.92/\textbf{52.14}/92.15 & 86.08/98.94/\underline{52.08}/92.26 & 86.81/98.82/40.70/91.87 & \underline{87.46}/\underline{99.06}/43.93/\underline{93.16} & \textbf{87.79}/\textbf{99.11}/46.38/\textbf{93.45} \\
    Bottle Cap & 88.01/\textbf{99.78}/42.86/\underline{98.56} & 86.95/99.76/\underline{47.80}/98.40 & 87.97/\underline{99.77}/\textbf{48.82}/98.52 & \textbf{91.91}/99.75/38.17/\textbf{98.57} & 90.55/99.71/41.25/98.40 & \underline{91.19}/99.73/39.45/98.52 \\
    Button Battery & 83.87/99.46/46.81/95.01 & 84.51/\underline{99.47}/\underline{49.54}/\underline{95.22} & 84.08/\textbf{99.50}/\textbf{52.41}/\textbf{95.25} & \textbf{90.77}/99.19/34.23/90.33 & 90.13/99.34/35.88/92.29 & \underline{90.53}/99.39/36.74/93.06 \\
    End Cap & 83.65/99.02/29.62/95.90 & 86.50/99.08/\textbf{37.62}/96.20 & 84.98/99.13/\underline{31.81}/96.16 & 89.69/98.97/27.19/96.39 & \textbf{90.67}/\underline{99.16}/29.15/\underline{97.18} & \underline{90.04}/\textbf{99.31}/30.46/\textbf{97.33} \\
    Eraser & 93.18/99.75/50.35/98.14 & 92.30/99.72/52.80/97.74 & 92.77/99.76/\underline{55.11}/98.07 & \textbf{94.92}/99.82/49.21/98.66 & 94.46/\underline{99.83}/53.34/\underline{98.71} & \underline{94.57}/\textbf{99.86}/\textbf{55.14}/\textbf{98.90} \\
    Fire Hood & 86.61/99.44/31.76/96.11 & 86.67/99.49/35.50/96.33 & \textbf{87.96}/\underline{99.52}/39.50/\underline{96.46} & 85.58/99.40/46.42/95.45 & 86.77/\underline{99.52}/\textbf{48.98}/96.45 & \underline{87.77}/\textbf{99.62}/\underline{48.87}/\textbf{96.83} \\
    Mint  & 77.77/98.40/29.04/90.13 & 79.39/98.69/\underline{30.54}/90.25 & 80.10/98.60/\textbf{32.25}/90.27 & 80.99/99.03/25.81/89.96 & \underline{82.31}/\underline{99.15}/27.58/\underline{90.98} & \textbf{83.03}/\textbf{99.23}/29.26/\textbf{91.99} \\
    Mounts & 87.08/99.49/43.29/98.02 & 87.06/99.54/\textbf{47.02}/98.09 & 87.02/99.50/45.02/98.05 & \textbf{90.32}/\underline{99.72}/39.88/98.55 & 89.47/\textbf{99.77}/\underline{46.16}/\textbf{98.91} & \underline{89.64}/\underline{99.72}/46.10/\underline{98.82} \\
    PCB   & 89.16/99.42/57.91/95.87 & 89.61/\underline{99.53}/\underline{60.38}/\underline{96.52} & \underline{89.90}/\textbf{99.57}/\textbf{61.33}/\textbf{96.64} & 86.33/98.69/38.07/92.37 & 89.14/99.36/46.96/95.32 & \textbf{90.45}/99.51/52.07/96.28 \\
    Phone Battery & \textbf{93.13}/\underline{99.75}/68.66/\underline{98.07} & \underline{92.87}/\underline{99.75}/\underline{72.17}/98.06 & 92.86/\textbf{99.78}/\textbf{73.11}/\textbf{98.09} & 91.29/99.58/64.39/96.63 & 92.27/99.70/67.06/97.46 & 92.72/99.72/68.31/97.32 \\
    Plastic Nut & 90.20/99.71/52.04/98.27 & 90.36/99.71/\underline{54.32}/98.31 & 90.91/\underline{99.74}/\textbf{55.70}/\underline{98.32} & 89.85/99.68/39.76/98.14 & \textbf{91.72}/99.68/40.89/98.05 & \underline{91.55}/\textbf{99.76}/44.19/\textbf{98.53} \\
    Plastic Plug &89.28/99.52/37.16/97.01 & 89.36/99.52/\underline{41.68}/97.01 & 90.70/\underline{99.60}/\textbf{44.91}/\underline{97.60} & \underline{90.88}/99.54/39.84/97.37 & 90.68/99.59/39.25/97.47 & \textbf{91.69}/\textbf{99.65}/41.14/\textbf{98.10} \\
    Porcelain Doll & 91.30/99.65/44.48/98.17 & 90.89/99.64/\underline{46.72}/98.06 & 91.01/99.63/\textbf{48.34}/98.04 & \underline{91.53}/99.67/41.92/98.38 & 91.13/\underline{99.71}/43.83/\underline{98.50} & \textbf{92.56}/\textbf{99.74}/45.68/\textbf{98.59} \\
    Regulator & 82.77/99.48/42.59/96.68 & 82.33/99.45/\underline{50.01}/96.39 & 83.88/\underline{99.57}/\textbf{50.82}/\underline{97.29} & 80.90/99.36/41.07/96.03 & \underline{84.72}/99.45/44.20/96.45 & \textbf{85.78}/\textbf{99.62}/46.69/\textbf{97.43} \\
    Rolled Strip Base & 98.44/\underline{99.92}/61.24/99.67 & 98.36/\textbf{99.93}/\textbf{67.76}/\underline{99.70} & 98.55/\textbf{99.93}/\underline{66.49}/\textbf{99.71} & \textbf{99.09}/99.83/38.53/99.30 & \underline{99.08}/99.87/45.78/99.40 & \textbf{99.09}/99.88/49.02/99.42 \\
    Sim Card Set & 96.86/99.50/66.58/96.07 & 97.06/\textbf{99.61}/\textbf{69.71}/\textbf{96.69} & 96.76/99.49/\underline{67.58}/95.92 & 96.76/99.43/60.47/95.65 & \underline{97.09}/\underline{99.54}/60.73/\underline{96.22} & \textbf{97.84}/99.51/66.85/96.08 \\
    Switch & 93.41/96.89/58.08/93.59 & 94.38/97.18/61.66/94.07 & 94.03/\underline{97.22}/\textbf{62.16}/94.21 & 93.49/96.52/55.51/93.76 & \underline{95.49}/\textbf{97.32}/60.49/\textbf{94.95} & \textbf{95.93}/97.14/\underline{61.88}/\underline{94.91} \\
    Tape  & 97.28/99.78/61.17/99.06 & 97.65/99.79/\underline{66.71}/99.18 & 98.05/99.82/\textbf{67.44}/99.28 & 98.19/99.85/52.16/99.28 & \underline{98.35}/\underline{99.87}/56.36/\underline{99.37} & \textbf{98.48}/\textbf{99.88}/58.26/\textbf{99.40} \\
    Terminal Block & 92.73/99.81/54.14/99.17 & 93.38/\textbf{99.84}/\underline{57.91}/99.20 & 93.86/\underline{99.83}/\textbf{58.51}/\textbf{99.27} & 93.26/99.68/50.65/99.05 & \underline{94.12}/99.81/50.76/\underline{99.26} & \textbf{94.21}/99.76/52.28/99.18 \\
    Toothbrush & 89.94/\textbf{98.33}/38.52/\textbf{94.31} & 90.35/98.08/\underline{38.59}/93.76 & 91.14/\underline{98.27}/\textbf{42.42}/\underline{94.18} & 88.98/97.77/33.68/93.18 & \textbf{91.29}/97.59/35.43/92.59 & \underline{91.24}/97.95/38.00/93.52\\
    Toy   & 84.76/92.75/\underline{27.82}/89.26 & 83.45/92.64/27.49/89.11 & 84.79/92.33/\textbf{29.02}/89.35 & \underline{86.39}/\textbf{95.30}/25.04/91.30 & 85.87/95.13/25.38/\underline{91.57} & \textbf{86.57}/\underline{95.25}/26.44/\textbf{91.86} \\
    Toy Brick & 78.25/98.60/40.58/92.73 & 78.39/98.57/42.91/92.42 & 78.65/98.55/43.39/93.22 & \underline{88.07}/\underline{99.30}/47.39/\textbf{93.76} & 87.79/\underline{99.30}/\underline{49.75}/93.24 & \textbf{88.22}/\textbf{99.33}/\textbf{52.52}/\underline{93.47} \\
    Transistor1 & 94.98/99.17/54.26/96.15 & 94.94/99.22/\underline{55.81}/96.42 & 94.06/99.19/\textbf{56.93}/96.25 & 95.66/99.33/50.56/97.14 & \underline{96.02}/\underline{99.41}/52.18/\underline{97.49} & \textbf{96.29}/\textbf{99.44}/54.45/\textbf{97.56} \\
    U-block & 91.79/99.78/56.57/98.05 & 91.81/99.78/\underline{61.11}/97.92 & 92.42/99.79/\textbf{65.01}/98.14 & 93.01/99.78/47.67/98.60 & \textbf{93.64}/\underline{99.80}/50.78/\underline{98.74} & \underline{93.49}/\textbf{99.83}/53.80/\textbf{98.86} \\
    USB   & 92.07/99.13/44.62/96.59 & \underline{92.75}/\underline{99.22}/\underline{47.57}/\underline{96.88} & \textbf{93.25}/\textbf{99.29}/\textbf{49.46}/\textbf{97.20} & 87.91/98.57/37.10/94.80 & 91.23/98.95/41.93/96.41 & 91.68/99.01/43.73/96.77 \\
    USB Adaptor & 85.12/99.23/33.07/93.20 & \underline{85.95}/99.24/\textbf{40.68}/93.32 & 85.58/99.15/\underline{40.59}/92.80 & 85.42/\underline{99.29}/29.79/94.43 & 85.72/\textbf{99.45}/32.19/\textbf{95.85} & \textbf{87.92}/\textbf{99.45}/35.43/\underline{95.35} \\
    VC Pill & 91.06/98.82/68.73/93.01 & 90.55/98.87/\underline{70.14}/93.01 & 90.96/98.69/70.10/91.87 & 93.05/99.53/68.14/\underline{96.81} & \textbf{93.49}/\textbf{99.58}/69.99/\textbf{97.16} & \underline{93.20}/\underline{99.55}/\textbf{71.68}/96.74 \\
    Wooden Beads & 88.79/99.28/57.33/94.75 & 88.67/99.17/\underline{59.66}/93.97 & 89.97/99.30/\textbf{64.34}/94.90 & 91.59/99.52/52.92/96.38 & \underline{91.67}/\underline{99.55}/51.87/\underline{96.49} & \textbf{92.73}/\textbf{99.65}/57.83/\textbf{97.29} \\
    Wood Stick & 85.42/99.20/60.31/93.95 & 85.52/99.29/55.44/94.45 & 85.43/99.27/59.45/94.29 & \underline{90.52}/99.13/\underline{60.43}/94.99 & \textbf{90.86}/\underline{99.34}/58.57/\underline{95.76} & \textbf{90.86}/\textbf{99.46}/\textbf{63.64}/\textbf{96.23} \\
    Zipper & 98.82/99.02/53.95/97.67 & \underline{98.99}/\underline{99.06}/55.94/\underline{97.76} & 98.95/\textbf{99.11}/\textbf{57.27}/\textbf{97.81} & 98.16/98.98/55.52/96.90 & 98.73/98.96/\underline{56.21}/96.74 & \textbf{99.12}/\underline{99.06}/55.64/97.40 \\
    \midrule
    \cellcolor{gray!15}\textbf{AVG} & \cellcolor{gray!15}89.39/99.03/48.80/95.82 & \cellcolor{gray!15}89.54/99.06/\underline{51.91}/95.89 & \cellcolor{gray!15}89.89/99.06/\textbf{53.05}/95.98 & \cellcolor{gray!15}90.71/99.10/44.41/95.80 & \cellcolor{gray!15}\underline{91.40}/\underline{99.22}/46.90/\underline{96.35} & \cellcolor{gray!15}\textbf{91.87}/\textbf{99.27}/49.06/\textbf{96.64} \\
    \bottomrule
    \end{tabular}%
    }
    \vspace{-0.1cm}
    \caption{Anomaly detection performance of ADiT-based methods on the Real-IAD dataset under the single-class setting, employing I-AUC (\%), P-AUC (\%), P-AP (\%), and PRO (\%) as metrics.}
  \label{tab:metrics6}%
\end{table*}%

\clearpage

\begin{table*}[t]
\centering
\vspace{-15.cm}
   \renewcommand\arraystretch{1.0}
   \resizebox{\linewidth}{!}{
    \begin{tabular}{c|cccc|cccc}
    \toprule
    \multirow{2}[2]{*}{Category} & \multicolumn{4}{c|}{ADiT-Base} & \multicolumn{4}{c}{ADiT-Large} \\
\cmidrule{2-9}    \multicolumn{1}{c|}{} & I-AUC & P-AUC & P-AP  & PRO   & I-AUC & P-AUC & P-AP  & PRO \\
    \midrule
    Bottle & \textbf{100.0 $\pm$ 0.00} & \textbf{98.90 $\pm$ 0.05} & \textbf{88.04 $\pm$ 0.29} & \textbf{97.35 $\pm$ 0.10} & 99.95 $\pm$ 0.07 & 98.75 $\pm$ 0.09 & 87.30 $\pm$ 0.53 & 97.13 $\pm$ 0.15 \\
    Cable & \textbf{97.06 $\pm$ 1.36} & \textbf{97.04 $\pm$ 0.31} & 67.26 $\pm$ 3.85 & \textbf{90.51 $\pm$ 0.92} & 95.82 $\pm$ 1.00 & 96.87 $\pm$ 0.30 & \textbf{70.40 $\pm$ 0.83} & 89.53 $\pm$ 0.59 \\
    Capsule & \textbf{97.67 $\pm$ 0.64} & \textbf{99.32 $\pm$ 0.06} & \textbf{69.99 $\pm$ 1.62} & \textbf{98.56 $\pm$ 0.14} & 96.66 $\pm$ 2.03 & 99.05 $\pm$ 0.22 & 65.24 $\pm$ 2.58 & 98.24 $\pm$ 0.30 \\
    Carpet & \textbf{100.0 $\pm$ 0.00} & 99.41 $\pm$ 0.03 & \textbf{82.61 $\pm$ 0.39} & 98.15 $\pm$ 0.08 & \textbf{100.0 $\pm$ 0.00} & \textbf{99.50 $\pm$ 0.01} & 81.01 $\pm$ 0.29 & \textbf{98.50 $\pm$ 0.05} \\
    Grid  & \textbf{98.58 $\pm$ 0.47} & \textbf{97.37 $\pm$ 0.40} & \textbf{50.72 $\pm$ 1.21} & \textbf{92.85 $\pm$ 1.18} & 98.55 $\pm$ 0.20 & 97.20 $\pm$ 0.57 & 47.65 $\pm$ 1.33 & 91.08 $\pm$ 1.39 \\
    Hazelnut & 97.09 $\pm$ 2.90 & 98.51 $\pm$ 0.16 & 60.21 $\pm$ 5.28 & 93.25 $\pm$ 0.71 & \textbf{98.15 $\pm$ 1.43} & \textbf{99.17 $\pm$ 0.14} & \textbf{80.78 $\pm$ 2.67} & \textbf{94.06 $\pm$ 1.28} \\
    Leather & \textbf{100.0 $\pm$ 0.00} & \textbf{99.72 $\pm$ 0.01} & \textbf{74.45 $\pm$ 0.57} & \textbf{99.53 $\pm$ 0.01} & \textbf{100.0 $\pm$ 0.00} & 99.67 $\pm$ 0.02 & 70.61 $\pm$ 1.01 & 99.42 $\pm$ 0.07 \\
    Metal Nut & 99.89 $\pm$ 0.09 & 95.54 $\pm$ 0.29 & 78.59 $\pm$ 0.69 & 93.91 $\pm$ 0.38 & \textbf{99.97 $\pm$ 0.07} & \textbf{95.88 $\pm$ 0.45} & \textbf{79.43 $\pm$ 1.67} & \textbf{94.73 $\pm$ 0.52} \\
    Pill  & 96.97 $\pm$ 0.75 & 99.14 $\pm$ 0.11 & 83.40 $\pm$ 1.20 & \textbf{98.70 $\pm$ 0.14} & \textbf{98.74 $\pm$ 0.42} & \textbf{99.33 $\pm$ 0.04} & \textbf{86.07 $\pm$ 1.12} & 98.65 $\pm$ 0.14 \\
    Screw & 81.00 $\pm$ 4.56 & 98.00 $\pm$ 0.29 & 42.00 $\pm$ 8.93 & 92.08 $\pm$ 1.09 & \textbf{86.13 $\pm$ 3.16} & \textbf{98.77 $\pm$ 0.15} & \textbf{57.29 $\pm$ 2.33} & \textbf{95.32 $\pm$ 0.58} \\
    Tile  & 99.61 $\pm$ 0.11 & 97.75 $\pm$ 0.07 & 80.50 $\pm$ 0.49 & 94.57 $\pm$ 0.11 & \textbf{99.62 $\pm$ 0.07} & \textbf{97.84 $\pm$ 0.04} & \textbf{80.64 $\pm$ 0.23} & \textbf{94.89 $\pm$ 0.07} \\
    Toothbrush & 98.50 $\pm$ 1.31 & 99.15 $\pm$ 0.21 & 65.94 $\pm$ 3.03 & 95.01 $\pm$ 0.94 & \textbf{99.72 $\pm$ 0.62} & \textbf{99.44 $\pm$ 0.10} & \textbf{72.72 $\pm$ 1.70} & \textbf{96.67 $\pm$ 0.51} \\
    Transistor & 94.85 $\pm$ 1.30 & 91.58 $\pm$ 1.63 & \textbf{52.78 $\pm$ 5.51} & 88.21 $\pm$ 1.97 & \textbf{96.08 $\pm$ 1.08} & \textbf{92.07 $\pm$ 0.81} & 52.58 $\pm$ 2.45 & \textbf{90.20 $\pm$ 1.14} \\
    Wood  & 99.68 $\pm$ 0.16 & \textbf{96.28 $\pm$ 0.28} & \textbf{78.57 $\pm$ 0.37} & 95.10 $\pm$ 0.36 & \textbf{99.76 $\pm$ 0.04} & 95.90 $\pm$ 0.11 & 77.92 $\pm$ 0.41 & \textbf{95.61 $\pm$ 0.35} \\
    Zipper & 97.91 $\pm$ 0.90 & 96.71 $\pm$ 0.13 & 59.08 $\pm$ 1.43 & 91.11 $\pm$ 0.29 & \textbf{99.51 $\pm$ 0.29} & \textbf{97.76 $\pm$ 0.37} & \textbf{66.52 $\pm$ 3.03} & \textbf{94.01 $\pm$ 0.73} \\
    \midrule
    \cellcolor{gray!15}\textbf{AVG}   & \cellcolor{gray!15}97.25 $\pm$ 0.19 & \cellcolor{gray!15}97.63 $\pm$ 0.10 & \cellcolor{gray!15}68.94 $\pm$ 0.94 & \cellcolor{gray!15}94.59 $\pm$ 0.19 & \cellcolor{gray!15}\textbf{97.91 $\pm$ 0.29} & \cellcolor{gray!15}\textbf{97.81 $\pm$ 0.09} & \cellcolor{gray!15}\textbf{71.74 $\pm$ 0.46} & \cellcolor{gray!15}\textbf{95.20 $\pm$ 0.15} \\
    \bottomrule
    \end{tabular}%
    }
    \caption{ Anomaly detection performance of the ADiT-based retrieval method on the MVTec-AD dataset under the 4-shot setting, evaluated over five runs.}
  \label{tab:metrics7}%
\end{table*}%


\end{document}